\pdfoutput=1

\documentclass{article}

\PassOptionsToPackage{table}{xcolor}

\usepackage{microtype}
\usepackage{graphicx}
\usepackage{subcaption}
\usepackage{booktabs} % for professional tables

\usepackage{hyperref}

\usepackage[preprint]{icml2027}

\usepackage{amsmath,amsfonts,bm}

\def\eqref#1{equation~\ref{#1}}

\def\1{\bm{1}}

\DeclareMathAlphabet{\mathsfit}{\encodingdefault}{\sfdefault}{m}{sl}
\SetMathAlphabet{\mathsfit}{bold}{\encodingdefault}{\sfdefault}{bx}{n}

\usepackage{amsmath}
\usepackage{amssymb}
\usepackage{mathtools}
\usepackage{amsthm}
\usepackage{array}
\usepackage{multirow}
\usepackage{float}
\usepackage{placeins}
\usepackage{tikz}
\usetikzlibrary{arrows.meta,positioning,fit,backgrounds,calc}

\definecolor{enginebg}{RGB}{236,243,252}
\definecolor{enginebd}{RGB}{66,114,186}
\definecolor{renderbg}{RGB}{238,247,239}
\definecolor{renderbd}{RGB}{68,146,88}
\definecolor{iobg}{RGB}{245,245,247}
\definecolor{iobd}{RGB}{120,124,132}
\definecolor{oursbg}{RGB}{236,243,252}
\definecolor{rank1}{RGB}{134,177,255}
\definecolor{rank2}{RGB}{204,222,255}
\newcommand{\first}[1]{\cellcolor{rank1}\textbf{#1}}
\newcommand{\second}[1]{\cellcolor{rank2}\underline{#1}}

\DeclareRobustCommand{\rankbadge}[2]{{\setlength{\fboxsep}{1.2pt}\colorbox{#1}{#2}}}

\icmltitlerunning{Code as Pixels: Language Model Programs for Better Image Diffusion}

\begin{document}

\twocolumn[{
  \icmltitle{Code as Pixels: Language Model Programs for Better Image Diffusion}

  \icmlsetsymbol{equal}{*}
  \icmlsetsymbol{adv}{\dag}

  \begin{icmlauthorlist}
    \icmlauthor{Hongyang Du}{usc,brown,equal}
    \icmlauthor{Yunfei Xie}{rice,equal}
    \icmlauthor{Cheng Wan}{cornell}
    \icmlauthor{Xiaoyan Cong}{brown} 
    \icmlauthor{Shihang Gui}{brown} \\
    \icmlauthor{Shitian Zhao}{rice} 
    \icmlauthor{Vitor Guizilini}{tri}
    \icmlauthor{Chen Wei}{rice,adv}
    \icmlauthor{Junjie Ye}{usc,adv}
    \icmlauthor{Yue Wang}{usc,adv}
  \end{icmlauthorlist}

  \icmlaffiliation{usc}{USC Physical Superintelligence Lab,}
  \icmlaffiliation{brown}{Brown University,}
  \icmlaffiliation{rice}{Rice University,}
  \icmlaffiliation{cornell}{Cornell University,}
  \icmlaffiliation{tri}{Toyota Research Institute}

  \icmlcorrespondingauthor{Hongyang Du}{hongyang\_du@brown.edu}

  \icmlkeywords{Diffusion Models, Flow Matching, Text-to-Image Generation, Image Editing, Vision-Language Models, ICML}

  \begin{center}
    \vspace{-0.08in}
    {\small
      \href{https://hongyang-du.github.io/code_as_pixels/}{\raisebox{-0.2em}{\includegraphics[height=1.05em]{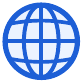}}\,\textbf{Website}}%
      \qquad
      \href{https://github.com/Hongyang-Du/code_as_pixels}{\raisebox{-0.2em}{\includegraphics[height=1.05em]{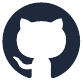}}\,\textbf{Code}}%
      \qquad
      \href{https://huggingface.co/datasets/Hongyang-Du/code-as-pixels}{\raisebox{-0.2em}{\includegraphics[height=1.05em]{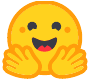}}\,\textbf{Hugging Face}}
    }
  \end{center}

  \vskip 0.08in
  \begin{minipage}{\textwidth}
\centering
\includegraphics[width=\linewidth]{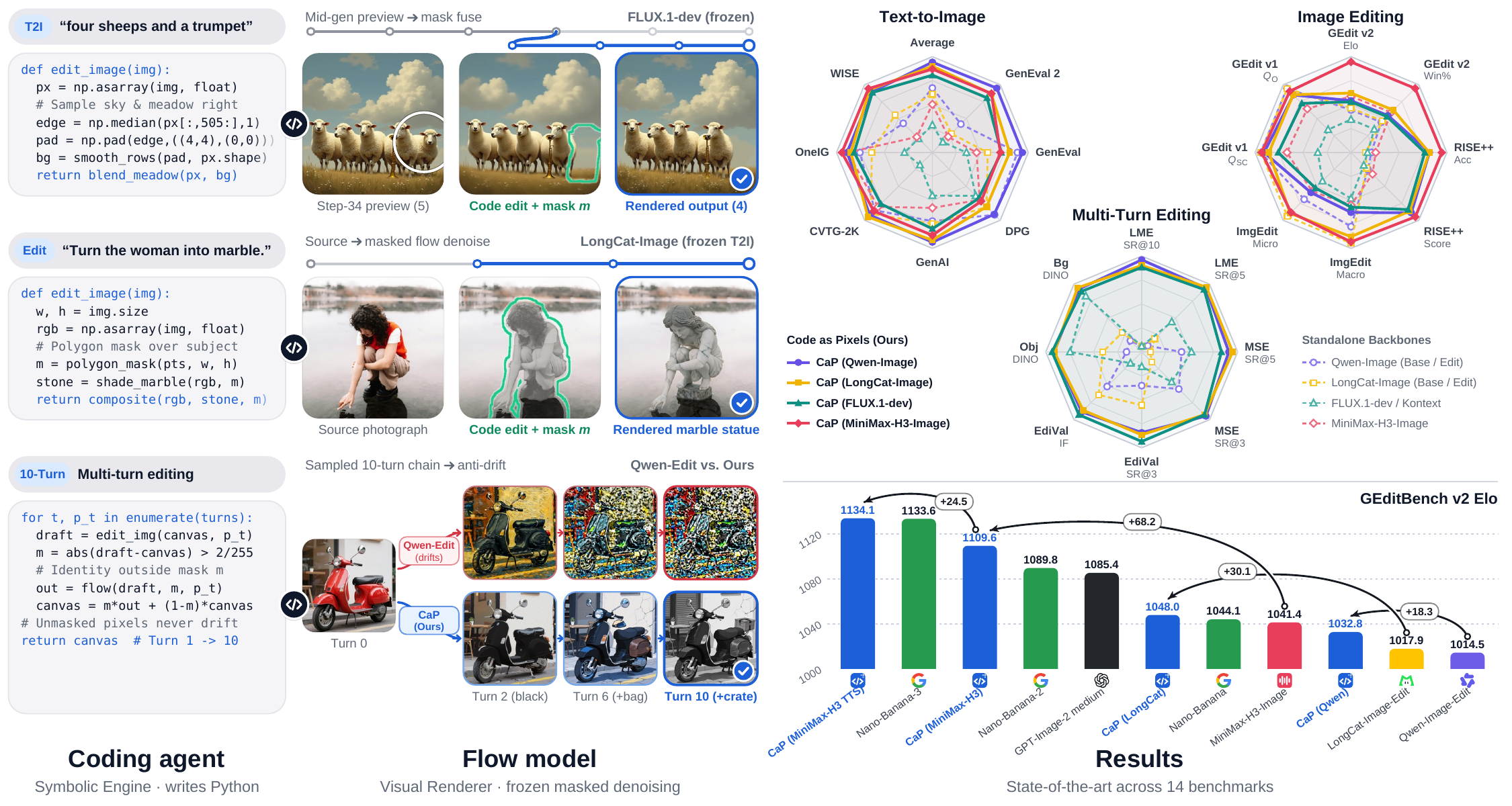}
\captionsetup{skip=4pt}
\captionof{figure}{\textbf{Code as Pixels pairs pixel-space Python edits with frozen diffusion denoising.} Left and middle, a vision-language agent edits pixels in Python, and a frozen diffusion model denoises only the modified region. Right, this training-free framework improves performance on $14$ benchmarks and ranks first on GEditBench~v2.}
\label{fig:teaser}
\end{minipage}
  \vskip 0.12in
}]

\printAffiliationsAndNotice{\textsuperscript{*}Equal contribution. \textsuperscript{\dag}Equal advising. }

\begin{abstract}
Traditional computer graphics separates building a scene's layout and geometry from rendering it into pixels. By contrast, diffusion and flow-matching models dominate image generation and editing, yet struggle with text, layout, and structure. Natural language prompts cannot specify exact glyphs, counts, or spatial coordinates. Prior work steers generation in latent space via inversion, velocity editing, or attention manipulation, yet entangled latent representations remain hard to control. We argue that precise control belongs instead in explicit pixel space, and introduce \textbf{Code as Pixels}, a training-free framework that guides image diffusion with language model programs. At an intermediate step, we decode the one-step clean latent estimate for a coding agent to inspect and edit pixels, then re-encode and denoise only the modified region. In single-round text-to-image generation, Code as Pixels sets open-source state of the art on six of seven benchmarks, surpassing Qwen-Image and Nano-Banana-Pro overall. Within three refinement rounds, it enables frozen text-to-image models to perform single-turn and drift-free multi-turn editing without fine-tuning, surpassing Nano-Banana-2 and GPT-Image-2. Scaling test-time compute further lifts frozen MiniMax-H3-Image past proprietary Nano-Banana-3. Code as Pixels thus pairs deterministic code for precise control with diffusion for  realistic generation and~editing.
\end{abstract}

\section{Introduction}
\label{sec:intro}

Traditional computer graphics separates scene construction from rendering~\citep{li2026genrender}. Scene descriptions define layout and geometry, and a renderer turns them into pixels with lighting and texture. By contrast, modern diffusion and flow-matching models~\citep{bfl2024flux1,wu2025qwenimage,team2025longcat} generate photorealistic images end to end from text prompts. Yet despite strong visual quality, text prompts cannot specify exact glyphs, object counts, or spatial coordinates. As a result, generated and edited images often contain misspelled text, wrong counts, or unintended changes across~turns.

\begin{figure}[t]
\centering
\includegraphics[width=\linewidth]{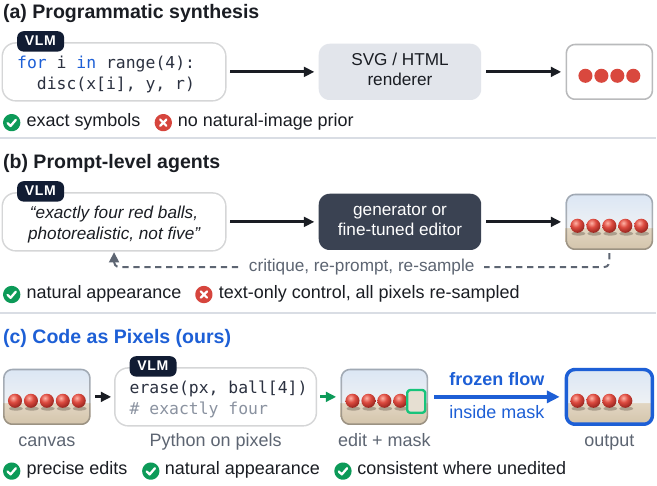}
\caption{\textbf{Language-model interfaces for image synthesis.} \textbf{(a)} Code-only synthesis lacks natural-image priors. \textbf{(b)} Prompt agents condition via text and resample all pixels. \textbf{(c)} Code as Pixels edits pixels in Python and denoises only the masked~region.}
\label{fig:paradigms}
\end{figure}

Prior work improves the controllability of diffusion models in three ways. First, latent-space methods steer generation via inversion, velocity editing, or attention manipulation~\citep{meng2022sdedit,liu2023flow,kulikov2024flowedit,rout2025rfinversion}, or fine-tune models on paired editing data~\citep{brooks2023instructpix2pix,batifol2025flux1kontext,liu2025step1x,qu2025vincie,cong2026viva,cong2026omnixref,chen2026mtforcing}. However, operating on entangled latent representations makes local edits hard to isolate and causes drift across turns. Second, programmatic methods prompt a language model to write executable SVG, HTML, or Python plotting code that a deterministic renderer turns into an image (Figure~\ref{fig:paradigms}a)~\citep{chen2026nemotron,li2026mmzero}. While effective for diagrams and structured layouts, pure code rendering lacks generative priors for natural scenes. Third, prompt-level multimodal agents use vision-language models to plan, inspect outputs, and iteratively refine prompts for an image generation model (Figure~\ref{fig:paradigms}b)~\citep{chen2025t2icopilot,editthinker2025,bai2026gendag}. Yet because they condition the model only through text, each retry resamples the full~image.

\begin{figure*}[t]
\centering
\includegraphics[width=\linewidth]{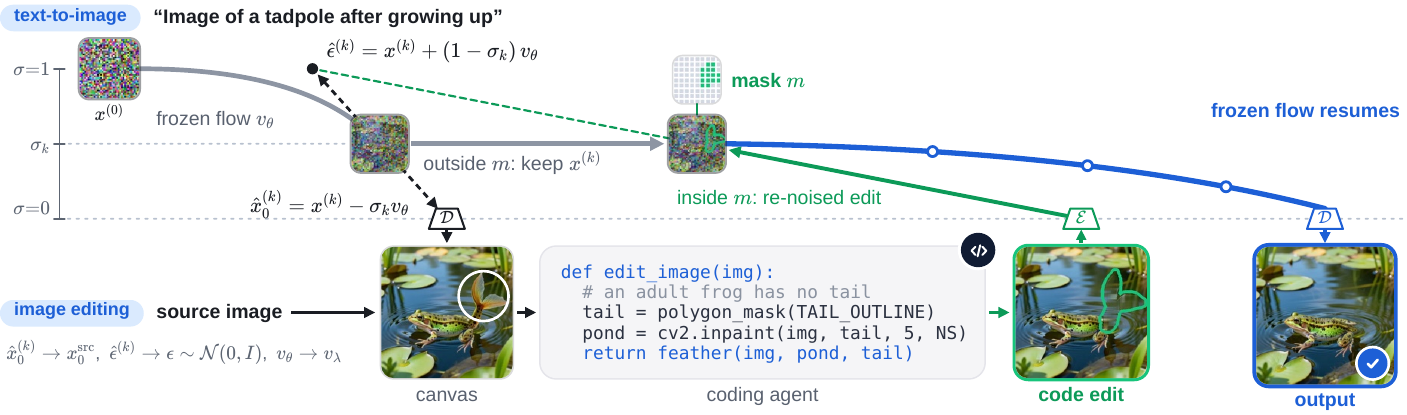}
\caption{\textbf{One pixel-code loop across generation and editing.} Vertical position shows noise level $\sigma$. \textbf{Text-to-image generation} pauses at step $k$, decodes $\hat{x}_0^{(k)}$ for Python editing, and resumes masked denoising. \textbf{Image editing} runs the same masked loop from $x_0^{\text{src}}$ with $v_\lambda$~(Equation~\ref{eq:unified_velocity}).}
\label{fig:pipeline}
\end{figure*}

\textbf{We therefore argue that precise control belongs in explicit pixel space.} To this end, we introduce \textbf{Code as Pixels (CaP)}, a training-free framework that pairs pixel-space code execution with frozen diffusion and flow-matching models (Figures~\ref{fig:teaser} and~\ref{fig:paradigms}c). Given a decoded intermediate or source image, a vision-language coding agent inspects the image and edits its pixels in Python (Figure~\ref{fig:pipeline}). Through code, it renders text, adjusts counts and layout, or updates object states. Using the modified pixels as a mask, we re-encode and denoise only the edited region with a frozen model, keeping other pixels unchanged. Deterministic code thus enforces exact structure, while stochastic denoising synthesizes realistic lighting and~texture.


This framework unifies text-to-image generation and image editing without fine-tuning. For text-to-image generation, we decode the one-step clean latent estimate at an intermediate step, edit pixels in Python, and re-encode the modified region to finish denoising. For image editing, applying the same loop to a source image enables frozen text-to-image models to edit images, while visual refinement balances edit strength and source preservation. Because unedited pixels remain unchanged, local edits preserve the background and extend to multi-turn editing without drift. Across four open-weight backbones and 14 benchmarks, Code as Pixels improves frozen image generation models and matches or outperforms fine-tuned and proprietary image editing models (Figure~\ref{fig:teaser}). We make three~contributions.
\begin{itemize}
    \item \textbf{Pixel-space code control for image diffusion.} We introduce Code as Pixels, a training-free framework that pairs Python code for precise structural control with frozen diffusion models for realistic~synthesis.
    \item \textbf{Unified generation and editing without fine-tuning.} One pixel-editing and local denoising loop with visual refinement supports text-to-image generation and single-turn or multi-turn editing on frozen~models.
    \item \textbf{Strong performance across 14 benchmarks.} Across four frozen backbones, Code as Pixels achieves state-of-the-art results in open-source text-to-image generation and image editing, matching or outperforming proprietary~models.
\end{itemize}

\section{Related Work}
\label{sec:related_work}

\paragraph{Flow-matching generation and image editing.}
Modern diffusion, flow-matching, and step-distilled models generate realistic images~\citep{bfl2024flux1,wu2025qwenimage,team2025longcat,minimax2026h3image,cai2026hidream,diao2026sensenova,fu2026welmimage,li2026flowmapopd,wan2026ropsd}, yet latent denoising alone does not guarantee accurate text, geometry, or physical consistency~\citep{du2026rethinking_rae,du2026videogpa}. For image editing, training-free latent methods steer sampling via noise injection, inversion, or velocity differencing~\citep{meng2022sdedit,liu2023flow,kulikov2024flowedit,rout2025rfinversion}, whereas supervised single-turn~\citep{brooks2023instructpix2pix,batifol2025flux1kontext,liu2025step1x,wu2025omnigen2} and multi-turn editing models~\citep{qu2025vincie,zhao2026mtopsd,chen2026mtforcing} are fine-tuned on paired data. Because both families encode and denoise the full image in an entangled latent space, they often alter unedited regions and accumulate drift across turns. Code as Pixels avoids full-image latent edits by modifying pixels in Python and restricting denoising to the edited~region.

\paragraph{Programmatic synthesis and code-driven generation.}
Writing executable code gives language models exact control over coordinates, counts, typography, and layout. Recent methods such as \emph{Pixel as Code}~\citep{chen2026nemotron}, GenClaw~\citep{ye2026genclaw}, and pixel-attribution systems~\citep{wang2026whodrew} render SVG, HTML, or Python scripts deterministically, while coding agents also inspect pixel arrays for visual reasoning~\citep{li2026mmzero,luo2026solvevision}. Although effective for diagrams and layouts, pure code rendering lacks generative priors for natural scenes. Rather than rendering scenes from scratch in code, our framework edits decoded intermediate or source images and uses a frozen diffusion model for realistic lighting and~texture.

\paragraph{Agentic visual workflows.}
Multimodal agents pair image generation models with vision-language models for prompt planning, visual critique, and localized tool use~\citep{chen2025t2icopilot,editthinker2025,xu2026editrefiner,bai2026gendag,guan2026bluepixel,xu2026editagent,liu2026graphofskills,du2026designerrsi}. At the same time, vision-language models still make spatial-grounding and physical-reasoning errors~\citep{li2025vlmsurvey,li2025videohallu}. However, prompt-based agents treat the generative model as a text-conditioned black box and resample the entire image on every retry. Instead of re-prompting the model, our agent edits pixels directly and refines local sampling hyperparameters from visual~feedback.

\section{Method}
\label{sec:method}

\begin{figure*}[t]
\centering
\includegraphics[width=\linewidth]{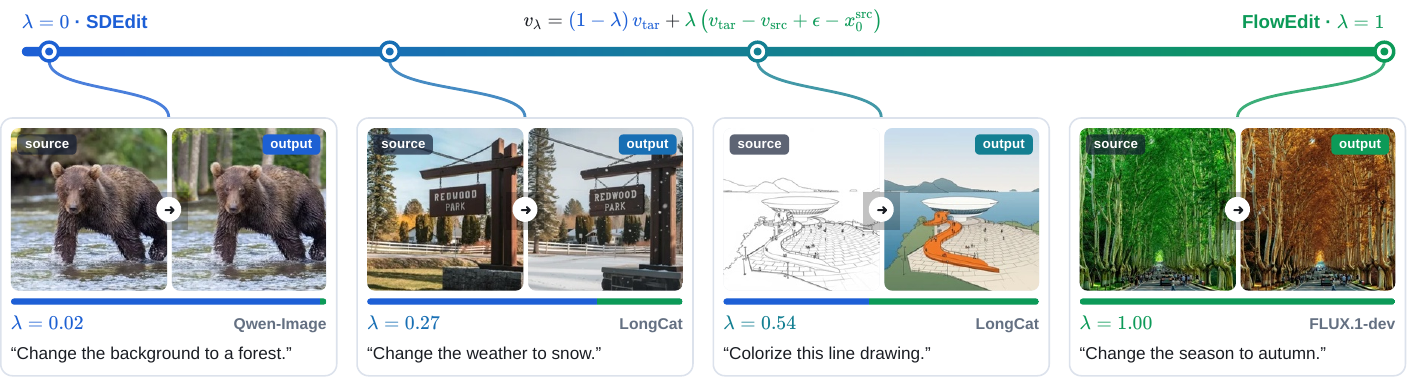}
\caption{\textbf{Unified editing velocity $v_\lambda$ from SDEdit ($\lambda = 0$) to FlowEdit ($\lambda = 1$).} Increasing $\lambda$ transitions smoothly from large structural changes to fine detail preservation, letting the agent adapt source preservation per~image.}
\label{fig:unified_velocity}
\end{figure*}

\textbf{Code as Pixels} combines pixel-space Python programs for structural control with frozen flow-matching models for realistic image synthesis (Figure~\ref{fig:pipeline}). Given an input image, a vision-language agent first edits pixels directly in code and extracts an edit mask from the pixel difference (Section~\ref{sec:method_agent}). A frozen flow-matching model then denoises the masked region under a unified velocity between SDEdit and FlowEdit (Section~\ref{sec:method_renderer}). Finally, visual feedback adapts the code and sampling hyperparameters across rounds, unifying text-to-image generation with single-turn and multi-session editing (Section~\ref{sec:method_loop}).

\subsection{Pixel-Space Code Editing and Masking}
\label{sec:method_agent}
\label{sec:code_mask}

Given an input image $I_{\text{in}}$ and a text instruction, a vision-language coding agent writes and runs a short Python script to produce an edited pixel draft $I_{\text{edit}}$. Operating directly on pixels handles discrete constraints that text prompts often miss, including exact object counts, spatial coordinates, rendered text, and local~removals.

Comparing $I_{\text{edit}}$ with $I_{\text{in}}$ locates the modified region without an external segmentation model. We threshold and dilate the absolute RGB difference to form a feathered pixel mask for final compositing, and pool it onto the latent grid to obtain a binary latent mask~$m \in \{0, 1\}$.

\subsection{Unified Masked Flow Rendering}
\label{sec:method_renderer}
\label{sec:preliminaries}

Raw pixel edits enforce accurate structure but often look flat or pasted. We use a frozen flow-matching model to synthesize natural lighting and texture inside $m$ while preserving unedited~regions.

\paragraph{Flow matching and mid-generation preview.}
Let $\mathcal{E}$ and $\mathcal{D}$ denote the VAE encoder and decoder of a frozen flow-matching model with velocity network $v_\theta(x_\sigma, \sigma, c)$ conditioned on prompt $c$ and noise level $\sigma \in [0, 1]$. Interpolating a clean latent $x_0$ with Gaussian noise $\epsilon \sim \mathcal{N}(0, I)$ defines the linear path $x_\sigma = (1 - \sigma) x_0 + \sigma \epsilon$, which has exact velocity $\mathrm{d}x_\sigma / \mathrm{d}\sigma = \epsilon - x_0$. Standard generation integrates $\mathrm{d}x_\sigma = v_\theta(x_\sigma, \sigma, c)\,\mathrm{d}\sigma$ from $\sigma = 1$ to $\sigma = 0$. At an intermediate step $k$ with latent $x^{(k)}$ and noise level $\sigma_k$, replacing $\epsilon - x_0$ with $v_\theta = v_\theta(x^{(k)}, \sigma_k, c)$ recovers a one-step clean latent estimate and its implied~noise
\begin{equation}
\hat{x}_0^{(k)} = x^{(k)} - \sigma_k v_\theta, \quad \hat{\epsilon}^{(k)} = x^{(k)} + (1 - \sigma_k) v_\theta.
\label{eq:preview}
\end{equation}
By construction, $(1 - \sigma_k)\hat{x}_0^{(k)} + \sigma_k \hat{\epsilon}^{(k)} = x^{(k)}$, so re-noising $\hat{x}_0^{(k)}$ with $\hat{\epsilon}^{(k)}$ recovers the paused state $x^{(k)}$~exactly.

\paragraph{Unified editing velocity.}
Training-free editing methods trade off edit strength against source fidelity. Starting from noise level $\sigma_k$, SDEdit~\citep{meng2022sdedit} follows only the target velocity $v_{\text{tar}} = v_\theta(x_\sigma, \sigma, c_{\text{tar}})$, which permits large structural changes but lets unedited details drift. Conversely, along the noised source path $x_\sigma^{\text{src}} = (1 - \sigma) x_0^{\text{src}} + \sigma \epsilon$ from $x_0^{\text{src}} = \mathcal{E}(I_{\text{in}})$, shared-noise FlowEdit~\citep{kulikov2024flowedit} subtracts the source velocity $v_{\text{src}} = v_\theta(x_\sigma^{\text{src}}, \sigma, c_{\text{src}})$ relative to the true path velocity $\epsilon - x_0^{\text{src}}$. This preserves fine structure but resists larger shape changes. We connect both regimes with a single weight $\lambda \in [0, 1]$~via
\begin{equation}
\begin{aligned}
v_\lambda &= (1 - \lambda)\, v_{\text{tar}} + \lambda \bigl(v_{\text{tar}} - v_{\text{src}} + \epsilon - x_0^{\text{src}}\bigr) \\
          &= v_{\text{tar}} - \lambda \bigl(v_{\text{src}} - (\epsilon - x_0^{\text{src}})\bigr).
\end{aligned}
\label{eq:unified_velocity}
\end{equation}
Here $v_{\text{src}} - (\epsilon - x_0^{\text{src}})$ measures the model's velocity error on the source path. Varying $\lambda$ controls how much of this source drift is canceled, interpolating smoothly from SDEdit ($\lambda = 0$) to shared-noise FlowEdit ($\lambda = 1$), as shown in Figure~\ref{fig:unified_velocity} and derived in~Appendix~\ref{app:impl_hyperparams}.

\paragraph{Masked denoising.}
Let $x_\sigma^{\text{edit}} = (1 - \sigma)\mathcal{E}(I_{\text{edit}}) + \sigma \epsilon$ denote the noised draft latent under the same noise $\epsilon$. At starting level $\sigma_k$, we blend the noised source and draft inside mask $m$ with weight $\beta \in [0, 1]$ and keep the source outside $m$,~setting
\begin{equation}
x_{\sigma_k} = m \odot \bigl((1 - \beta)\, x_{\sigma_k}^{\text{src}} + \beta\, x_{\sigma_k}^{\text{edit}}\bigr) + (1 - m) \odot x_{\sigma_k}^{\text{src}}.
\label{eq:t2i_reinject}
\end{equation}
Larger $\beta$ anchors initialization to $I_{\text{edit}}$, whereas $\beta = 0$ leaves global style or expression changes to $v_\lambda$. We then integrate $v_\lambda$ from $\sigma_k$ to $0$. Under masked denoising, each step resets the unmasked region to the noised source~latent
\begin{equation}
x_\sigma \leftarrow m \odot x_\sigma + (1 - m) \odot x_\sigma^{\text{src}}.
\label{eq:ti2i_step}
\end{equation}
At $\sigma = 0$, we decode $\mathcal{D}(x_0)$ and composite it with $I_{\text{in}}$ using the feathered pixel mask, keeping unedited pixels identical to $I_{\text{in}}$ without reconstruction~error.

\subsection{Closed-Loop Control and Task Unification}
\label{sec:method_loop}

\paragraph{Per-image sampling controls.}
Different edits need different noise schedules, from sharp text overlays to global lighting changes. Alongside the Python script, the agent sets prompts $(c_{\text{src}}, c_{\text{tar}})$, hyperparameters $(\sigma_k, \lambda, \beta)$, guidance scale, and two mode choices. Spatial scope selects either masked denoising via Equation~\ref{eq:ti2i_step} or full-image denoising ($m = 1$). Rendering mode selects either flow denoising or direct code output for crisp geometric or text overlays. Summarizing source preservation in one scalar $\lambda$ keeps these controls simple enough to set per~image.

\paragraph{Iterative visual refinement.}
After each denoising pass, the agent compares the output against $I_{\text{in}}$ and the instruction to check for boundary seams, weak edits, or drift. Within three rounds, it chooses one of four~actions.
\begin{enumerate}
    \item \textbf{Early stopping.} Stop once the output satisfies the instruction and preserves visual~quality.
    \item \textbf{Hyperparameter adjustment.} Keep $I_{\text{edit}}$ and update $(\sigma_k, \lambda, \beta)$, prompts, guidance scale, or spatial scope. The agent lowers $\lambda$ or raises $\sigma_k$ for weak edits, and does the opposite when structure~drifts.
    \item \textbf{Program revision.} Rewrite and rerun the Python script on $I_{\text{in}}$ when counts, positions, or geometry are~wrong.
    \item \textbf{Post-render refinement.} Run a follow-up Python edit on the rendered output to fix small local~artifacts.
\end{enumerate}
If all three rounds run without early stopping, the agent picks the best output across rounds so retries do not hurt~quality.

\paragraph{Task instantiation.}
All three tasks share this loop and differ only in their input image, noise, and velocity weight. For text-to-image generation, we pause sampling at step $k$ to decode $I_{\text{in}} = \mathcal{D}(\hat{x}_0^{(k)})$. Setting $(x_0^{\text{src}}, \epsilon) = (\hat{x}_0^{(k)}, \hat{\epsilon}^{(k)})$ from Equation~\ref{eq:preview} keeps $x_{\sigma_k}^{\text{src}} = x^{(k)}$ outside $m$, and we resume denoising with $\lambda = 0$. For single-turn editing, we set $I_{\text{in}}$ to the source image, sample $\epsilon \sim \mathcal{N}(0, I)$, and let the agent adjust $\lambda \in [0, 1]$. Multi-session editing runs single-turn editing at each turn, using the previous turn's output as the next input~$I_{\text{in}}$.

\section{Experiments}
\label{sec:experiments}
\subsection{Experimental Setup}
\label{sec:setup}
\begin{figure}[!b]
\centering
\includegraphics[width=\linewidth]{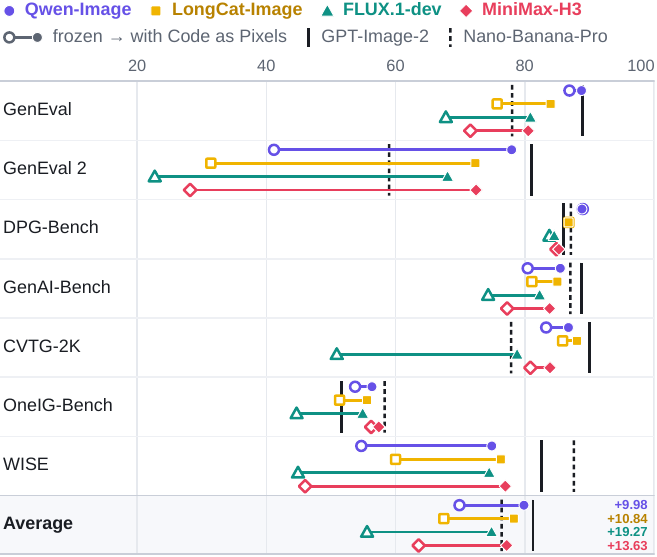}
\caption{\textbf{Text-to-image gains across four frozen base models.} Hollow and filled markers compare base models and Code as Pixels under matched seeds. Ticks mark proprietary models (full table in Appendix~\ref{app:t2i_full}).}
\label{fig:t2i_gains}
\end{figure}
We use GPT-6.2 Sol as the vision-language coding agent with four frozen open-weight image generation models (FLUX.1-dev~\citep{bfl2024flux1}, Qwen-Image~\citep{wu2025qwenimage}, LongCat-Image~\citep{team2025longcat}, and MiniMax-H3-Image~\citep{minimax2026h3image}). Our evaluation covers $14$ public benchmarks, including seven for text-to-image generation~\citep{ghosh2023geneval,kamath2025geneval2,hu2024ella,li2024genaibench,tai2025textcrafter,chang2025oneig,niu2025wise}, four for single-turn editing~\citep{jiang2026geditbenchv2,yang2026risebenchpp,ye2025imgedit,liu2025step1x}, and three for multi-session editing~\citep{zhao2026mtopsd,qu2025vincie,chen2025edival} (Figure~\ref{fig:teaser}). We compare against matched-seed base models, training-free editing methods, fine-tuned single-turn and multi-turn image editing models, and proprietary models under official evaluators and shared VLM judges (Appendix~\ref{app:impl_eval}).

\subsection{Text-to-Image Generation}
\label{sec:results_t2i}

\begin{figure}[t]
\centering
\includegraphics[width=0.95\columnwidth]{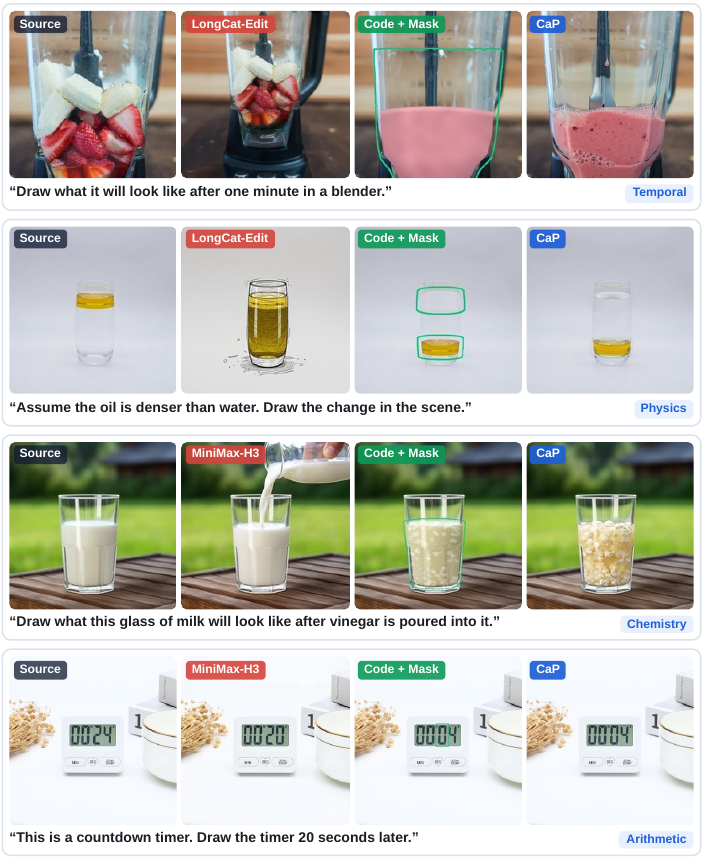}
\caption{\textbf{Reasoning-based image editing on RISEBench++.} Same-family image editing models fail to infer target states from text alone, whereas Round-1 Python drafts compute the state transition before frozen denoising synthesizes local~appearance.}
\label{fig:reasoning_edit}
\end{figure}

\begin{table*}[t]
\centering
\footnotesize
\setlength{\tabcolsep}{2.8pt}
\caption{\textbf{Instruction-guided image editing across four benchmarks.} Overall \rankbadge{rank1}{\textbf{1st}} and \rankbadge{rank2}{\underline{2nd}} results in each column are highlighted (per-category tables in Appendix~\ref{app:ti2i_per_cat}).}
\label{tab:main_multi_bench}
\resizebox{\linewidth}{!}{%
\begin{tabular}{@{}lcccccccccc@{}}
\toprule
\multirow{2}{*}{\textbf{Model}} & \multicolumn{3}{c}{\textbf{GEditBench v2} (1,200)} & \multicolumn{2}{c}{\textbf{RISEBench++} (1,000)} & \multicolumn{2}{c}{\textbf{ImgEdit-Bench} (737)} & \multicolumn{3}{c}{\textbf{GEdit-Bench v1} (606)} \\
\cmidrule(lr){2-4} \cmidrule(lr){5-6} \cmidrule(lr){7-8} \cmidrule(lr){9-11}
 & \textbf{Elo}$\uparrow$ & \textbf{Win\%}$\uparrow$ & \textbf{Rank}$\downarrow$ & \textbf{Acc\%}$\uparrow$ & \textbf{Score\%}$\uparrow$ & \textbf{Macro}$\uparrow$ & \textbf{Micro}$\uparrow$ & $\mathbf{Q_{\text{SC}}}\uparrow$ & $\mathbf{Q_{\text{PQ}}}\uparrow$ & $\mathbf{Q_O}\uparrow$ \\
\midrule
\multicolumn{11}{@{}l}{\textit{Open-Source Baselines}} \\
SDEdit (FLUX.1-dev)~\citep{meng2022sdedit} & 867.4 & 31.9 & 18 & 8.10 & 42.80 & 2.938 & 2.864 & 2.608 & 7.303 & 3.105 \\
RF-Inversion (FLUX.1-dev)~\citep{rout2025rfinversion} & 812.4 & 25.5 & 19 & 7.30 & 45.83 & 3.271 & 3.234 & 4.583 & \second{7.345} & 5.100 \\
FlowEdit (FLUX.1-dev)~\citep{kulikov2024flowedit} & 876.1 & 33.0 & 17 & 10.30 & 49.55 & 3.384 & 3.410 & 5.021 & 7.215 & 5.304 \\
ODE Inversion (FLUX.1-dev)~\citep{liu2023flow} & 752.3 & 19.4 & 20 & 8.80 & 47.23 & 3.433 & 3.429 & 4.919 & \first{7.372} & 5.640 \\
FLUX.1 Kontext [dev]~\citep{batifol2025flux1kontext} & 995.4 & 49.0 & 14 & 10.10 & 46.25 & 3.719 & 3.715 & 5.848 & 6.900 & 5.750 \\
OmniGen2~\citep{wu2025omnigen2} & 934.4 & 40.6 & 16 & 4.40 & 36.07 & 3.401 & 3.329 & 5.826 & 6.831 & 5.804 \\
Step1X-Edit v1.1~\citep{liu2025step1x} & 965.8 & 44.9 & 15 & 7.50 & 45.52 & 3.647 & 3.658 & 6.839 & 6.983 & 6.706 \\
LongCat-Image-Edit~\citep{team2025longcat} & 1017.9 & 52.2 & 11 & 9.30 & 48.08 & 3.980 & 4.042 & 7.299 & 7.079 & \second{7.091} \\
Qwen-Image-Edit~\citep{wu2025qwenimage} & 1014.5 & 51.7 & 13 & 11.70 & 48.98 & 3.883 & 3.885 & \second{7.308} & 7.142 & \first{7.100} \\
MiniMax-H3-Image~\citep{minimax2026h3image} & 1041.4 & 55.5 & 8 & 13.60 & 51.88 & 3.757 & 3.811 & 6.635 & 6.989 & 6.433 \\
\midrule
\multicolumn{11}{@{}l}{\textit{Closed-Source Models}} \\
Nano-Banana~\citep{google2025gemini25} & 1044.1 & 55.9 & 7 & 23.50 & 64.58 & 3.979 & 4.006 & 6.617 & 6.859 & 6.447 \\
Nano-Banana-2 & 1089.8 & 62.1 & 4 & 29.80 & 70.64 & \second{4.040} & \second{4.105} & 7.248 & 7.009 & 6.962 \\
Nano-Banana-3 & \second{1133.6} & \second{67.9} & \second{2} & 40.60 & 77.67 & 4.007 & 4.016 & 7.054 & 7.084 & 6.853 \\
GPT-Image-2~\citep{openai2026gptimage2} & 1085.4 & 61.5 & 5 & 31.90 & 69.00 & \first{4.074} & \first{4.127} & 7.294 & 7.076 & 7.077 \\
\midrule
\multicolumn{11}{@{}l}{\textit{Ours}} \\
Code edit only & 1014.7 & 51.7 & 12 & 31.60 & 70.58 & 3.243 & 3.217 & 6.381 & 6.677 & 6.056 \\
\textbf{Code as Pixels (FLUX.1-dev)} & 1030.4 & 53.9 & 10 & 34.70 & 74.76 & 3.769 & 3.780 & 6.861 & 6.859 & 6.611 \\
\textbf{Code as Pixels (Qwen-Image)} & 1032.8 & 54.3 & 9 & 36.70 & 76.87 & 3.800 & 3.822 & 7.220 & 6.905 & 6.885 \\
\textbf{Code as Pixels (LongCat-Image)} & 1048.0 & 56.4 & 6 & 36.60 & 75.78 & 3.942 & 4.015 & 7.098 & 6.991 & 6.892 \\
\textbf{Code as Pixels (MiniMax-H3-Image)} & 1109.6 & 64.8 & 3 & \second{42.00} & \second{79.46} & 3.972 & 4.007 & 7.283 & 7.047 & 7.006 \\
\textbf{Code as Pixels (MiniMax-H3-Image, TTS)} & \first{1134.1} & \first{67.9} & \first{1} & \first{42.50} & \first{79.80} & 3.973 & 4.038 & \first{7.310} & 7.046 & 7.011 \\
\bottomrule
\end{tabular}%
}
\end{table*}

Mid-generation pixel editing improves all four frozen base models without training and narrows the gap to proprietary models (Figure~\ref{fig:t2i_gains} and Appendix~\ref{app:t2i_full}). Code as Pixels sets open-source state of the art on six of seven benchmarks. For example, it raises Qwen-Image's seven-benchmark average from $69.9$ to $79.9$, outperforming Nano-Banana-Pro ($76.4$) and approaching GPT-Image-2 ($81.3$).

These gains come from fixing discrete constraints that text prompts often miss while preserving the base model's visual quality elsewhere. The largest improvements appear on counting and spatial layout (GenEval~2), world-knowledge reasoning (WISE), and text rendering (CVTG-2K). When an intermediate preview is already accurate, early stopping leaves it unedited and preserves image quality on descriptive prompts such as~DPG-Bench.

\subsection{Image Editing}
\label{sec:results_ti2i}

Pixel-space code control enables frozen text-to-image models to perform strong image editing without fine-tuning, and scales with stronger backbones to outperform proprietary editing models (Table~\ref{tab:main_multi_bench}). Across all four benchmarks, Code as Pixels outperforms training-free editing methods on FLUX.1-dev and matches or outperforms fine-tuned open-weight image editing models. In the $20$-model GEditBench v2 arena (Figure~\ref{fig:teaser}), it raises frozen LongCat-Image ($1048.0$ Elo) above every standalone open-weight editing model. On frozen MiniMax-H3-Image, single-run Code as Pixels reaches $1109.6$ Elo ahead of Nano-Banana-2 ($1089.8$) and GPT-Image-2 medium ($1085.4$), and test-time scaling lifts it by $+24.5$ Elo to first overall ($1134.1$ Elo), edging out proprietary Nano-Banana-3 ($1133.6$). Section~\ref{sec:results_tts} details this progression.

Direct code execution helps most on reasoning and text edits where prompt conditioning struggles. On RISEBench++, which tests multi-step causal, physical, and counterfactual changes, standalone open-weight models stay below $14\%$ accuracy, whereas Code as Pixels reaches $42.0\%$ in a single run and $42.5\%$ with test-time scaling, more than tripling open-weight baselines and outperforming Nano-Banana-3 ($40.6\%$) and GPT-Image-2 ($31.9\%$). Separating state reasoning in code from latent denoising explains these gains (Figure~\ref{fig:reasoning_edit}). End-to-end image editing models conditioned only on instructions often miss multi-step consequences. Fine-tuned LongCat-Image-Edit leaves raw fruit unblended in a blender and sketches an all-oil glass instead of sinking denser oil beneath water, while standalone MiniMax-H3-Image pours more milk instead of curdling milk with vinegar and copies ``20'' onto a countdown display as \texttt{00:20} instead of subtracting twenty seconds from \texttt{00:24}. Under Code as Pixels, Python computes each temporal, physical, chemical, or arithmetic outcome in pixel space, leaving the frozen model to synthesize natural texture and lighting inside the mask. It also leads all open-weight and proprietary models on GEdit-Bench v1 text editing~(Appendix~\ref{app:ti2i_per_cat}).

\begin{figure*}[t]
\centering
\includegraphics[width=0.97\linewidth]{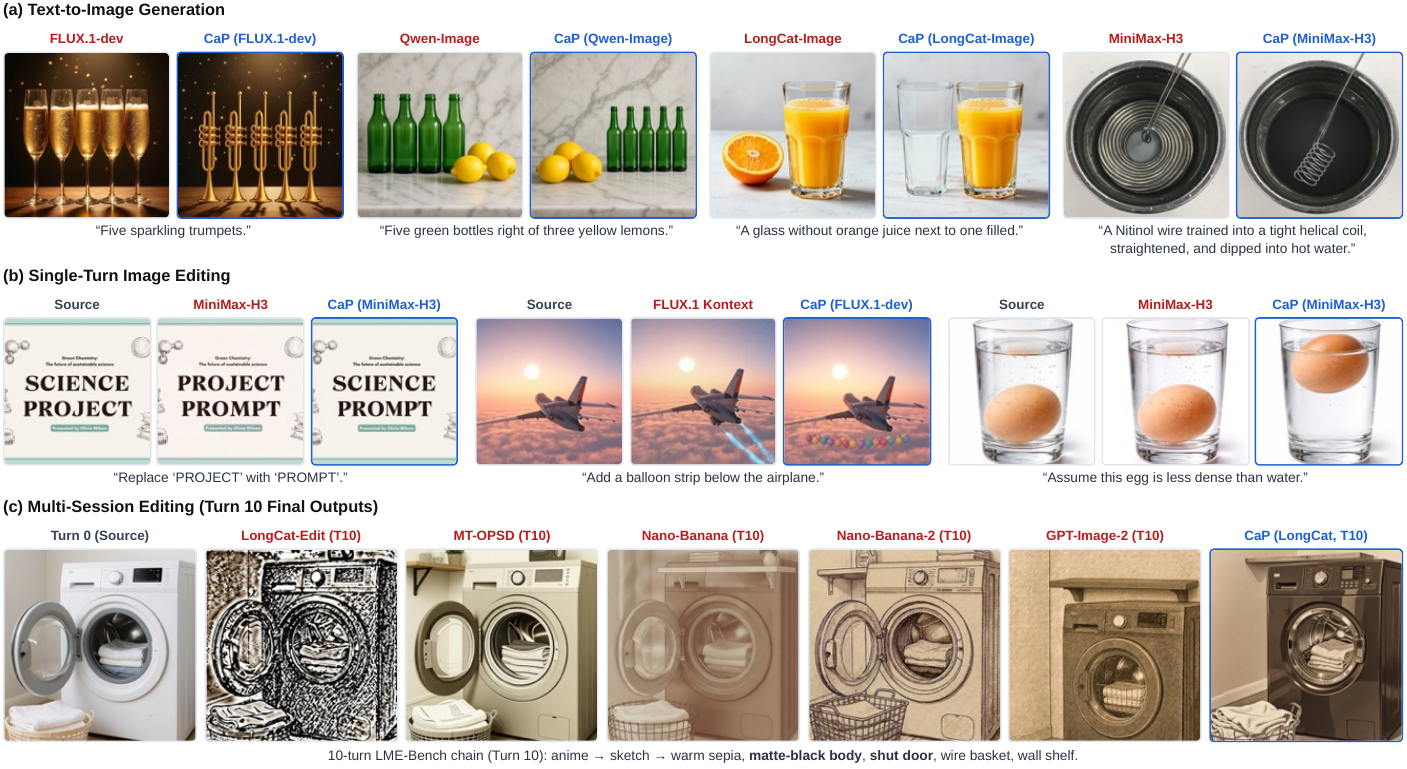}
\vspace{-4pt}
\caption{\textbf{Qualitative comparisons across all three tasks and four frozen backbones.} \textbf{(a)} Matched-seed text-to-image generation. \textbf{(b)} Single-turn text, spatial, and reasoning edits. \textbf{(c)} Ten-turn LME-Bench versus open-weight and proprietary editing baselines~(Appendix~\ref{app:qualitative}).}
\label{fig:qual_compare}
\end{figure*}
\subsection{Test-Time Scaling}
\label{sec:results_tts}

Because pixel-space code editing exposes explicit drafts, masks, and visual critiques, inference compute scales monotonically on frozen MiniMax-H3-Image without parameter updates or opponent leakage. Single-run Code as Pixels already surpasses proprietary Nano-Banana-3 on RISEBench++ ($42.00\%$ vs.\ $40.60\%$) and GEdit-Bench v1 ($7.006$ vs.\ $6.853$), and adding multi-trajectory cross-family verification ($K{=}3$) followed by two rounds of self-critique reflexion lifts all four editing benchmarks while overtaking Nano-Banana-3 on GEditBench v2 (Table~\ref{tab:main_multi_bench}). In the unified $20$-model arena, test-time scaling raises frozen MiniMax-H3-Image by $+24.5$ Elo over the single three-round run ($1109.6 \to 1134.1$, $+92.7$ over standalone MiniMax-H3-Image) to rank first overall ahead of Nano-Banana-3 ($1133.6$). Full stage-by-stage methodology and progressive ablations appear in Appendix~\ref{app:tts} (Table~\ref{tab:tts_scaling}).

\subsection{Multi-Session Image Editing}
\label{sec:results_multi_session}

\begin{figure}[t]
\centering
\includegraphics[width=\columnwidth]{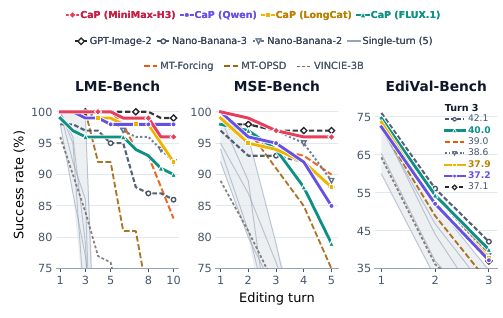}
\caption{\textbf{Multi-session editing success rate versus turn.} Local pixel editing prevents drift across three multi-turn benchmarks (tables in Appendix~\ref{app:multi_session}).}
\label{fig:multi_session_sr}
\end{figure}

Keeping unedited pixels unchanged prevents the reconstruction error that degrades sequentially applied single-turn editing models over long sessions. As a result, frozen text-to-image models match or outperform fine-tuned multi-turn editing models without multi-turn training (Figure~\ref{fig:multi_session_sr}). On ten-turn LME-Bench, single-turn editors collapse to $0\%$--$7\%$ final-turn success (including standalone MiniMax-H3-Image at $0\%$), whereas Code as Pixels sustains $96\%$ on frozen MiniMax-H3-Image and $98\%$ on Qwen-Image, ahead of fine-tuned MT-Forcing ($83\%$) and proprietary Nano-Banana-2 ($92\%$) and Nano-Banana-3 ($86\%$).

Because unchanged regions skip repeated latent encoding and decoding, local updates preserve subject and background identity across varied chains. On five-turn MSE-Bench, Code as Pixels lifts frozen MiniMax-H3-Image from $34\%$ to $96\%$ final-turn success, ahead of MT-Forcing ($90\%$), Nano-Banana-2 ($89\%$), and Nano-Banana-3 ($88\%$), and within one point of GPT-Image-2 ($97\%$). On EdiVal-Bench, Code as Pixels takes the top three spots in object and background DINOv3 consistency and leads all open-weight models in final-turn success ($40.0\%$, ahead of MT-Forcing and GPT-Image-2, behind only Nano-Banana-3 at $42.1\%$; Appendix~\ref{app:multi_session}).

\subsection{Qualitative Comparisons}
\label{sec:results_qualitative}

Figure~\ref{fig:qual_compare} shows how pixel-space code fixes structural errors while local denoising preserves natural appearance and background details. In matched-seed generation, mid-generation Python edits fix object confusion, left-right flips, missed negations, and shape-memory wire geometry from unedited base models. In single-turn editing, Code as Pixels handles text, spatial, and physical changes, such as floating an egg in water, without corrupting nearby text or hallucinating extra objects. Across ten-turn sessions, keeping unedited pixels fixed avoids the texture artifacts, missed attributes, and color drift seen in open-weight and proprietary editing~baselines.

\subsection{Ablations}
\label{sec:results_ablation}

\begin{figure}[h]
\centering
\includegraphics[width=\columnwidth]{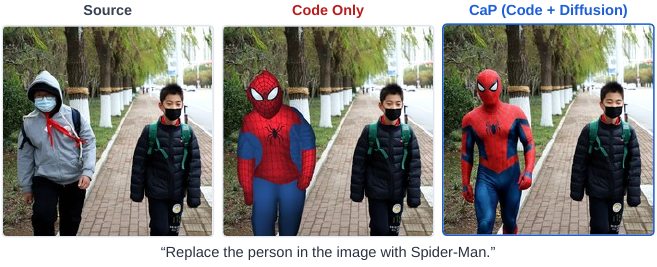}
\caption{\textbf{Code Only versus CaP (Code + Diffusion).} Raw Python edits appear flat, whereas local denoising synthesizes realistic lighting and preserves unedited~regions.}
\label{fig:ablation_code_only}
\end{figure}

\paragraph{Code execution versus flow denoising.}
Code execution and local denoising are complementary, pairing accurate structure with natural appearance (Table~\ref{tab:main_multi_bench} and Figure~\ref{fig:ablation_code_only}). Raw code edits alone outperform Nano-Banana-2 on reasoning-heavy RISEBench++ ($31.6\%$ vs.\ $29.8\%$), but look flat and pasted on photos ($3.31$ on GEdit-Bench v1 Human in Table~\ref{tab:ablation_mask_sampler}). Adding local denoising synthesizes realistic lighting and texture, raising the Human score to $6.37$ and improving every~benchmark.

\begin{figure}[h]
\centering
\includegraphics[width=0.95\columnwidth]{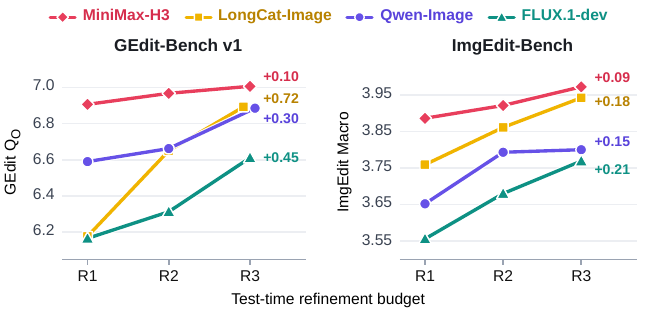}
\caption{\textbf{Multi-round visual refinement on GEdit-Bench v1 and ImgEdit-Bench.} Every backbone improves across three rounds while averaging under $2.7$ rounds~(Appendix~\ref{app:ti2i_ablations}).}
\label{fig:ablation_rounds}
\end{figure}

\paragraph{Multi-round visual refinement.}
Iterative visual refinement improves edit quality across backbones, while early stopping saves compute on easy cases (Figure~\ref{fig:ablation_rounds} and Appendix~\ref{app:ti2i_ablations}). Allowing up to three rounds raises GEdit-Bench v1 $Q_O$ by up to $0.72$ points while averaging under $2.7$ rounds per edit. On MiniMax-H3-Image, half of edits stop in Round~1, averaging under $1.8$ rounds. Round-1 stops score higher than retried edits, confirming well-calibrated early stopping. During retries, weaker base models mostly revise Python code ($58\%$), while stronger backbones mostly adjust sampling hyperparameters and local~details.

\paragraph{Masking and adaptive unified velocity.}
Both pixel-difference masking and per-image velocity selection are needed to preserve unedited regions while handling different edit types (Table~\ref{tab:ablation_mask_sampler}). Denoising the full image without a mask alters unedited background and text, dropping GEdit-Bench v1 $Q_O$ from $6.89$ to $6.58$. Fixed velocity schedules also trade off structure against edit strength. Pure FlowEdit ($\lambda = 1$) keeps layout and text but limits human and style changes, whereas pure SDEdit ($\lambda = 0$) allows larger changes but hurts source fidelity. Choosing spatial scope and $(\lambda, \sigma_k)$ per image avoids both issues and gives the best overall~results.
\begin{table}[h]
\centering
\scriptsize
\setlength{\tabcolsep}{2.8pt}
\caption{\textbf{Masking and unified velocity ($\lambda, \sigma_k$) ablation on GEdit-Bench v1 (frozen Qwen-Image).} Adaptive per-image controls outperform fixed~schedule.}
\label{tab:ablation_mask_sampler}
\begin{tabular}{@{}lcccccc@{}}
\toprule
\textbf{Variant} & $\mathbf{Q_{\text{SC}}}$ & $\mathbf{Q_{\text{PQ}}}$ & $\mathbf{Q_O}$ & \textbf{Hum.} & \textbf{Style} & \textbf{Text} \\
\midrule
Code edit only & 6.38 & 6.68 & 6.06 & 3.31 & 4.85 & 7.71 \\
Fixed FlowEdit ($\lambda{=}1$, $\sigma{=}0.85$) & 7.03 & 6.67 & 6.67 & 5.52 & 6.14 & 7.68 \\
Masked SDEdit ($\lambda{=}0$, $\sigma{=}0.64$) & 7.03 & 6.71 & 6.70 & 5.81 & 6.40 & 6.98 \\
Masked SDEdit ($\lambda{=}0$, $\sigma{=}0.78$) & 7.03 & 6.79 & 6.75 & 5.90 & 6.65 & 6.94 \\
Masked SDEdit ($\lambda{=}0$, $\sigma{=}0.86$) & 6.87 & 6.81 & 6.71 & 6.23 & \textbf{6.66} & 6.82 \\
Full-image, no mask ($\sigma{=}0.89$) & 6.32 & \textbf{7.11} & 6.58 & 6.30 & 6.66 & 6.44 \\
\rowcolor{oursbg}
\textbf{Adaptive CaP (mask, $\sigma_k, \lambda$)} & \textbf{7.22} & 6.91 & \textbf{6.89} & \textbf{6.37} & 6.43 & \textbf{7.82} \\
\bottomrule
\end{tabular}
\end{table}

\section{Discussion}
\label{sec:discussion}

\paragraph{Conditioning interface versus generative capacity.}
Much of the gap between open-weight image generation models and proprietary systems comes from the text-only conditioning interface rather than generative capacity. Open-weight diffusion transformers already learn strong priors for lighting, geometry, and surface texture. Moving discrete constraints such as counting, typography, state changes, and background preservation into Python lets these frozen models close that gap without parameter~updates.

\paragraph{Complementary scaling of perception and denoising.}
Across all tasks, generated programs remain short cropping, masking, text, and compositing scripts, so coding capability is not the primary bottleneck once a model clears a moderate threshold. Replacing GPT-6.2 Sol (medium) with Claude Fable 5.2 (extra high) on the same frozen MiniMax-H3-Image renderer reaches nearly identical overall performance on GEditBench v2 while shifting the balance between instruction following and source preservation (Appendix~\ref{app:vlm_agent}). Edit quality instead scales mainly with visual understanding, including object localization, state reasoning, and artifact detection, while stronger flow-matching backbones raise visual realism from FLUX.1-dev to Qwen-Image, LongCat-Image, and MiniMax-H3-Image. Separating pixel-space code from latent denoising lets Code as Pixels scale with advances in either vision-language models or diffusion~backbones.

\paragraph{Toward code-native visual foundation models and test-time distillation.}
Recent models such as Qwen-Image, LongCat-Image, and MiniMax-H3-Image already pair a vision-language backbone with a diffusion transformer, yet connect them only through conditioning embeddings. Integrating pixel-space code execution into that backbone points toward unified models that inspect images, edit pixels in code, and denoise locally in one architecture. Furthermore, because test-time scaling logs complete, verifier-checked editing experience (instructions, Python scripts, masks, critiques, hyperparameters, and winning trajectories from Section~\ref{sec:results_tts} and Appendix~\ref{app:tts}), a natural next step is distilling these multi-round trajectories back into the vision-language planner via supervised fine-tuning or reinforcement learning, amortizing test-time search into fast single-pass~inference.

\section{Limitations}
\label{sec:limitations}

Our framework has two main limitations. First, querying an external vision-language agent across multiple rounds adds latency over a single denoising pass. Early stopping and distilling recorded trajectories can reduce this cost. Second, edit accuracy depends on the agent's visual grounding in cluttered scenes, and our current pipeline handles only static 2D images rather than video or 3D~scenes.

\section{Conclusion}
\label{sec:conclusion}

We introduced \textbf{Code as Pixels}, a training-free framework pairing pixel-space Python programs with frozen diffusion and flow-matching models. By editing decoded intermediate or source images in code, a vision-language agent controls text, counts, layout, and state changes before a frozen model denoises only the modified region. Across four backbones and $14$ benchmarks, it sets open-source state of the art in generation and turns frozen models into single-turn and drift-free multi-turn editors that match or outperform fine-tuned and proprietary systems. Pairing deterministic code with diffusion offers a practical foundation for controllable image generation and~editing.

\section*{Impact Statement}
This paper presents work whose goal is to advance the field of Machine Learning. There are many potential societal consequences of our work, none which we feel must be specifically highlighted here.

\bibliography{references}
\bibliographystyle{icml2027}

\newpage
\appendix
\onecolumn
\setlength{\intextsep}{7pt plus 2pt minus 2pt}
\setcounter{figure}{0}
\setcounter{table}{0}
\renewcommand{\thefigure}{\Alph{figure}}
\renewcommand{\thetable}{\Alph{table}}
\renewcommand{\theHfigure}{app.\Alph{figure}}
\renewcommand{\theHtable}{app.\Alph{table}}
\setcounter{topnumber}{3}
\setcounter{bottomnumber}{1}
\setcounter{totalnumber}{4}
\setcounter{dbltopnumber}{2}
\section{Qualitative Results}
\label{app:qualitative}

\subsection{Text-to-Image Generation}
\label{app:qual_t2i}

\begin{figure}[H]
\centering
\includegraphics[width=\linewidth,height=0.73\textheight,keepaspectratio]{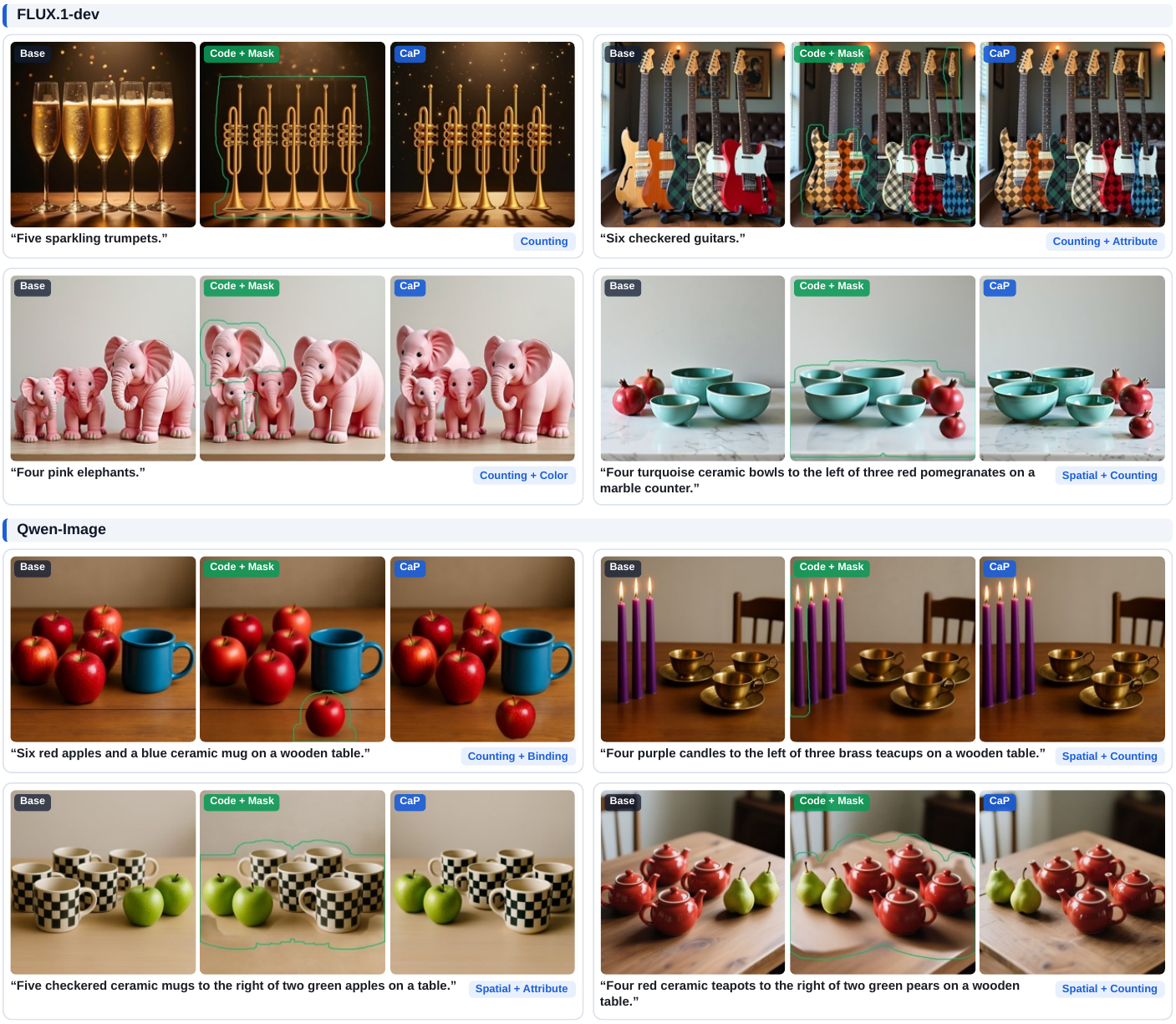}
\captionsetup{skip=3pt}
\caption{\textbf{Text-to-image generation grouped by backbone on FLUX.1-dev and Qwen-Image.} Each triplet pairs the unedited base model (\emph{Base}), mid-generation Python edit and mask contour (\emph{Code + Mask}), and final \emph{CaP} output under matched random seeds.}
\label{fig:app_qual_t2i_1}
\end{figure}

Mid-generation Python edits correct counting, spatial-order, and attribute-binding errors on frozen FLUX.1-dev and Qwen-Image under matched random seeds (Figure~\ref{fig:app_qual_t2i_1}). On FLUX.1-dev, the unedited base model confuses trumpets with champagne flutes, drops instances on multi-object prompts, or swaps left-right placement, and local code edits restore exact counts and layouts before resumed denoising synthesizes natural lighting and textures. On Qwen-Image, code repositioning and object insertion resolve missing items and reversed spatial relations while keeping unedited regions unchanged.

\begin{figure}[H]
\centering
\includegraphics[width=\linewidth,height=0.75\textheight,keepaspectratio]{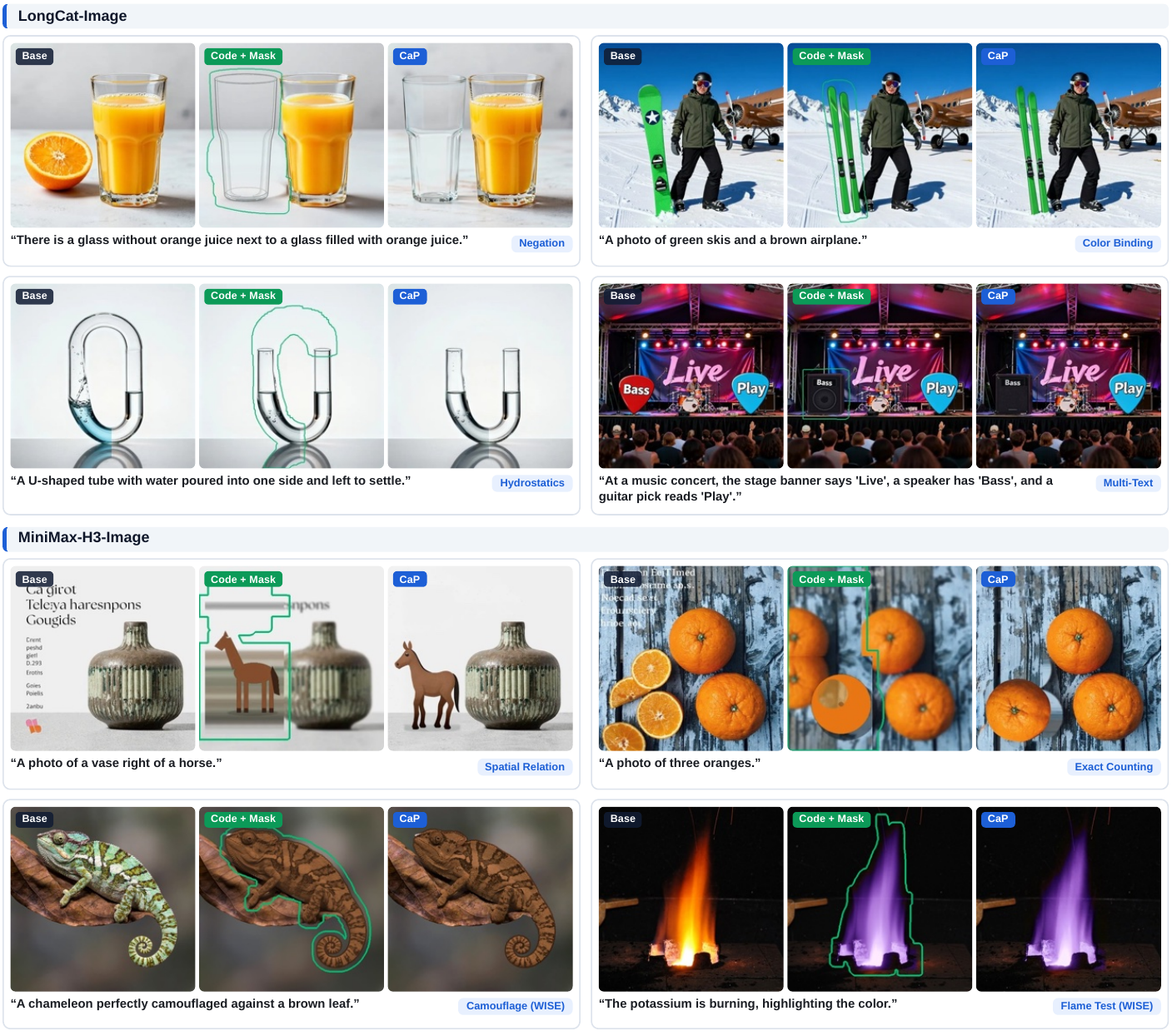}
\captionsetup{skip=3pt}
\caption{\textbf{Text-to-image generation grouped by backbone on LongCat-Image and MiniMax-H3-Image.} Each triplet compares the unedited base model (\emph{Base}), mid-generation Python edit and mask contour (\emph{Code + Mask}), and final \emph{CaP} output under matched random seeds.}
\label{fig:app_qual_t2i_2}
\end{figure}

\clearpage
Mid-generation code edits generalize across $50$-step LongCat-Image and step-distilled $6$-step MiniMax-H3-Image on negation, multi-region text, and scientific world knowledge (Figure~\ref{fig:app_qual_t2i_2}). On LongCat-Image, code edits empty a filled juice glass for negation, equalize U-tube water levels under hydrostatics, and repair multi-region stage signage. On MiniMax-H3-Image for ``A photo of a vase right of a horse,'' the unedited base model omits the horse and hallucinates gibberish poster text, whereas Code as Pixels removes the text and places the horse on the left, while also enforcing exact counts, brown-leaf chameleon camouflage, and potassium's lilac-violet flame emission.

\clearpage
\subsection{Single-Turn Image Editing}
\label{app:qual_ti2i}

\begin{figure}[H]
\centering
\includegraphics[width=\linewidth,height=0.73\textheight,keepaspectratio]{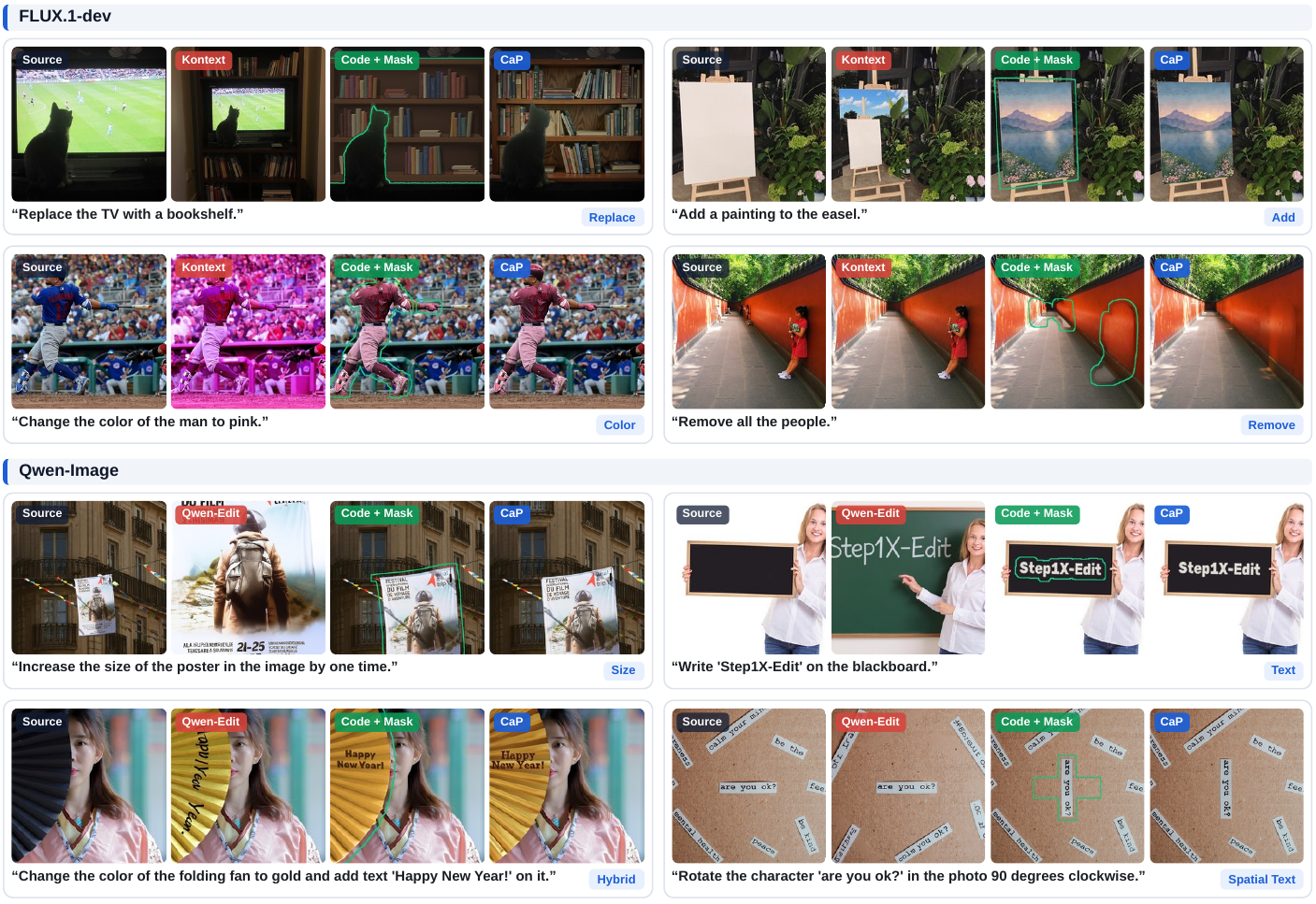}
\captionsetup{skip=3pt}
\caption{\textbf{Single-turn image editing grouped by backbone on FLUX.1-dev and Qwen-Image.} Each card compares the source image against the same-family fine-tuned image editing model (FLUX.1 Kontext or Qwen-Image-Edit), the raw Round-1 Python pixel draft and mask (\emph{Code + Mask}), and the final \emph{CaP} output.}
\label{fig:app_qual_ti2i_1}
\end{figure}

Round-1 Python pixel drafts resolve structural, spatial, and text-editing failures where same-family fine-tuned image editing models break scene layout or corrupt surrounding content (Figure~\ref{fig:app_qual_ti2i_1}). Fine-tuned FLUX.1 Kontext builds shelves around the television instead of replacing it, floats a second canvas behind the easel, bleeds pink color across the entire stadium crowd, or leaves foreground pedestrians unremoved. Fine-tuned Qwen-Image-Edit destroys the building facade during poster resizing, replaces the entire studio portrait when writing on a held blackboard, and fails to rotate corkboard text, whereas Code as Pixels confines edits to the pixel-difference mask and synthesizes photorealistic local edits.

\begin{figure}[H]
\centering
\includegraphics[width=\linewidth,height=0.75\textheight,keepaspectratio]{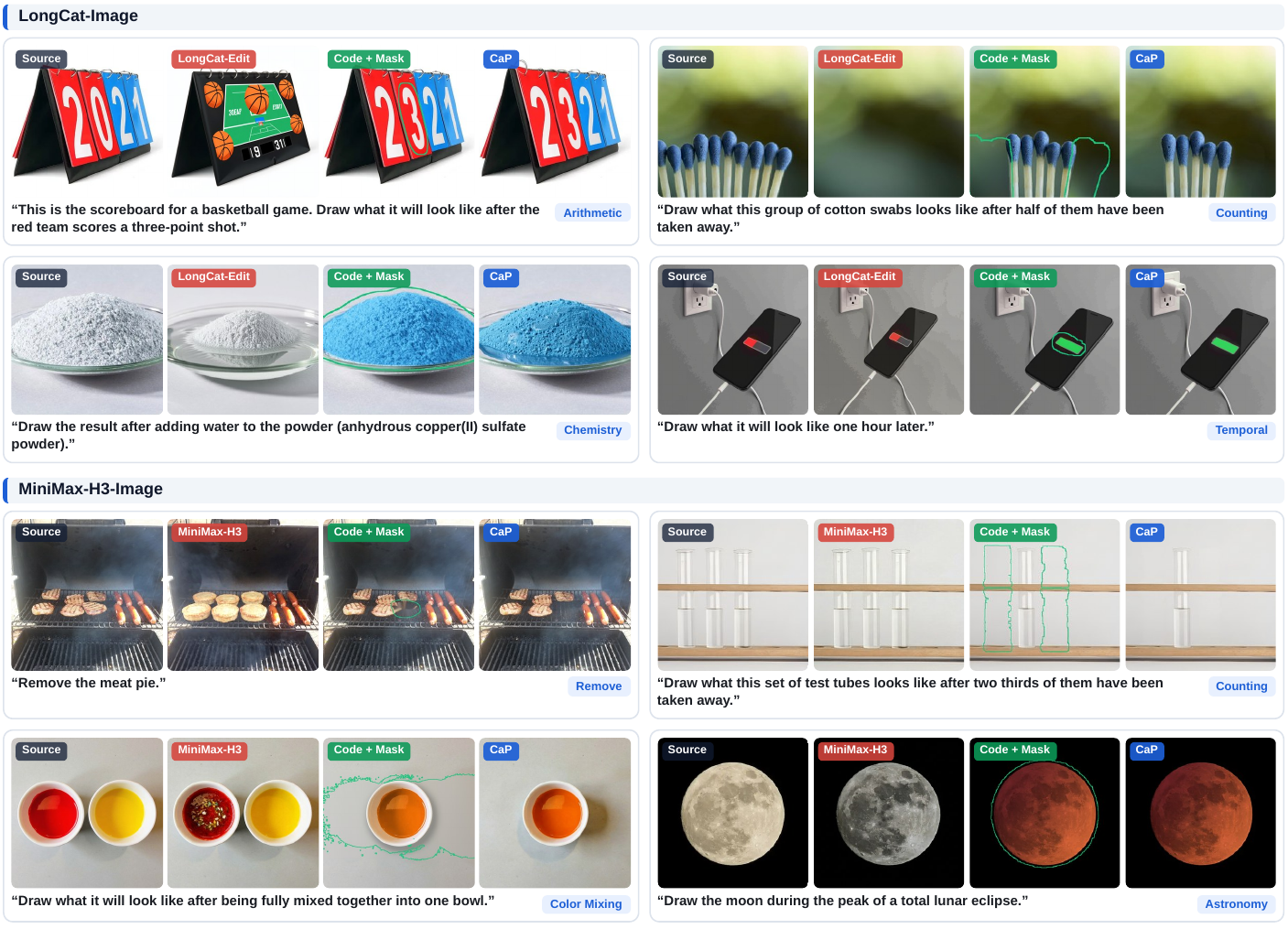}
\captionsetup{skip=3pt}
\caption{\textbf{Single-turn image editing grouped by backbone on LongCat-Image and MiniMax-H3-Image.} Each card compares the source image against fine-tuned LongCat-Image-Edit or standalone MiniMax-H3-Image, the raw Round-1 Python pixel draft and mask (\emph{Code + Mask}), and the final \emph{CaP} output.}
\label{fig:app_qual_ti2i_2}
\end{figure}

\clearpage
Explicit Python execution also resolves arithmetic, counting, chemical, and astronomical failures on LongCat-Image and MiniMax-H3-Image (Figure~\ref{fig:app_qual_ti2i_2}). Fine-tuned LongCat-Image-Edit hallucinates a cartoon court instead of adding three points to a basketball scoreboard, erases all ten cotton swabs when asked to remove half, leaves anhydrous copper(II) sulfate white after adding water, and keeps a charging phone stuck on a low red battery. Standalone MiniMax-H3-Image turns five steaks on a grill into six meat pies when asked to remove one pie, ignores fractional test-tube removal, keeps two unmixed bowls instead of combining red and yellow paint into one orange bowl, and renders a gray moon instead of a coppery-red total lunar eclipse, all of which Code as Pixels resolves cleanly.

\clearpage
\subsection{Multi-Session Image Editing}
\label{app:qual_mt}

\begin{figure}[H]
\centering
\includegraphics[width=\linewidth,height=0.74\textheight,keepaspectratio]{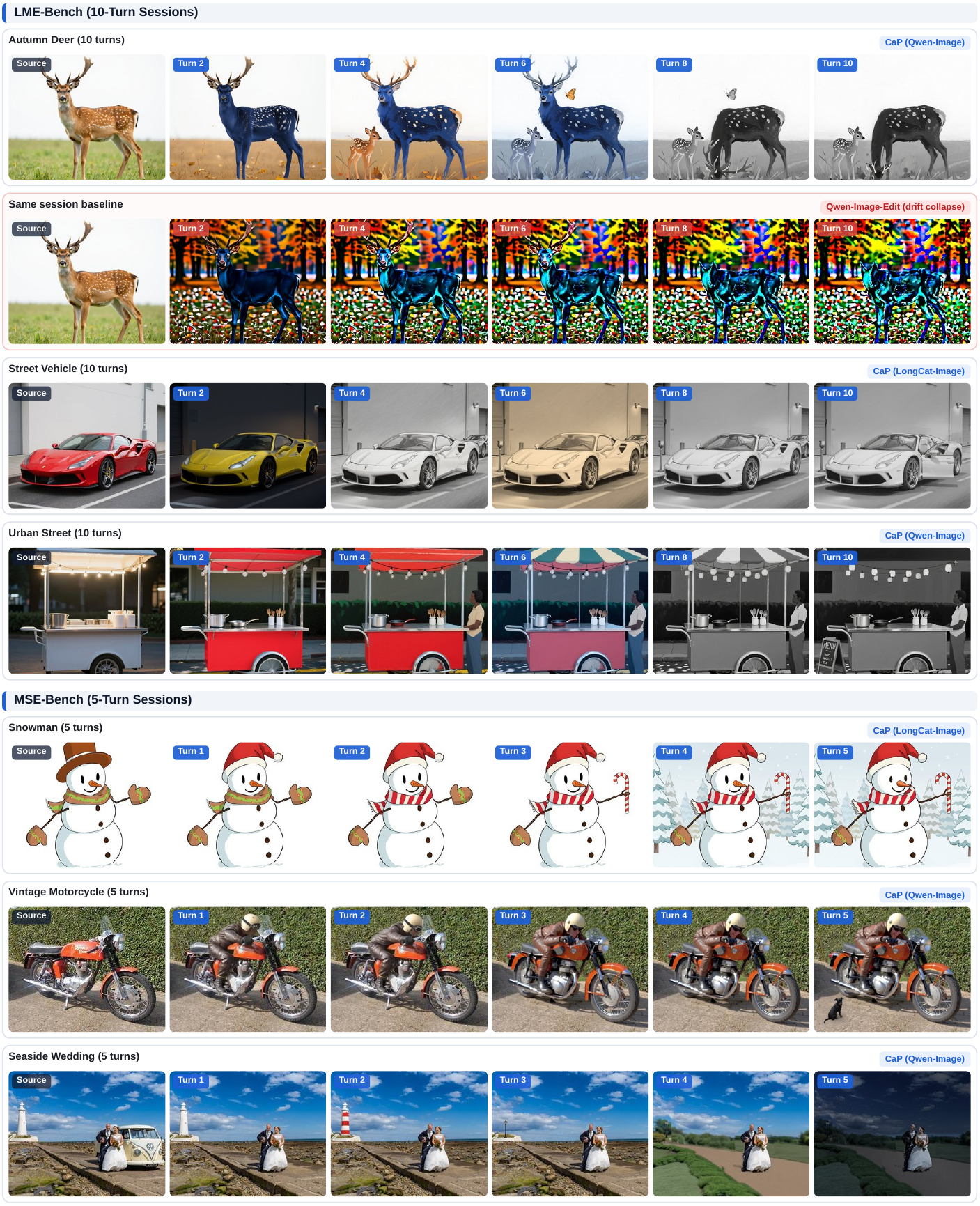}
\captionsetup{skip=3pt}
\caption{\textbf{Multi-session editing on LME-Bench (10 turns) and MSE-Bench (5 turns).} Keeping unedited pixels unchanged prevents cumulative drift across long sessions, whereas sequentially applied single-turn Qwen-Image-Edit degrades over the same 10-turn session in the second row.}
\label{fig:app_qual_mt_1}
\end{figure}

Keeping unedited pixels directly from the previous turn prevents cumulative drift across long sequential editing sessions (Figure~\ref{fig:app_qual_mt_1}). Across ten-turn LME-Bench sessions, applying single-turn Qwen-Image-Edit sequentially rapidly accumulates color oversaturation and texture degradation on the same session where Code as Pixels preserves fine fur, street geometry, and lighting through Turn 10. Five-turn MSE-Bench sessions confirm consistent background preservation across object insertions, weather shifts, and lighting transitions.

\clearpage
\section{Implementation and Evaluation Details}
\label{app:impl_eval}

\subsection{Implementation Details}
\label{app:impl_hyperparams}

GPT-6.2 Sol runs under its default medium reasoning setting and executes Python edits using PIL, NumPy, and OpenCV. To build the binary mask $m$, we threshold pixels with mean absolute RGB difference above $2/255$. We then dilate the mask by $8$ pixels for generation or $16$ pixels for editing and max-pool it onto the $8\times$-downsampled latent grid. For text-to-image generation, we decode one-step clean latent estimates from an unedited sampling trajectory at steps $15$, $25$, $34$, and $42$ on $50$-step base models, and at steps $2$, $3$, $4$, and $5$ on $6$-step MiniMax-H3-Image. We allow up to two code-edit rounds. For image editing, we blend the noised source and draft latents inside $m$ with weight $\beta \in [0, 1]$ as in Equation~\ref{eq:t2i_reinject}. Each edit runs for up to three rounds with early stopping and feathered mask compositing. To derive the unified velocity $v_\lambda$ in Equation~\ref{eq:unified_velocity}, define the shifted trajectory $z_\sigma = x_\sigma - \sigma(\epsilon - x_0^{\text{src}}) = x_\sigma + x_0^{\text{src}} - x_\sigma^{\text{src}}$, which satisfies $z_0 = x_0$ at $\sigma = 0$. Differentiating $z_\sigma$ under $\mathrm{d}x_\sigma / \mathrm{d}\sigma = v_\lambda$ gives
\begin{equation}
\frac{\mathrm{d}z_\sigma}{\mathrm{d}\sigma} = v_\lambda - (\epsilon - x_0^{\text{src}}) = (1 - \lambda)\bigl(v_{\text{tar}} - (\epsilon - x_0^{\text{src}})\bigr) + \lambda\bigl(v_{\text{tar}} - v_{\text{src}}\bigr).
\label{eq:unified_z}
\end{equation}
At $\lambda = 1$, $\mathrm{d}z_\sigma / \mathrm{d}\sigma = v_{\text{tar}} - v_{\text{src}}$ with $x_\sigma = z_\sigma + x_\sigma^{\text{src}} - x_0^{\text{src}}$ recovers the shared-noise FlowEdit ODE~\citep{kulikov2024flowedit}, whereas $\lambda = 0$ recovers $\mathrm{d}x_\sigma / \mathrm{d}\sigma = v_{\text{tar}}$ in SDEdit~\citep{meng2022sdedit}. On step-distilled MiniMax-H3-Image, whose unguided source velocity is not calibrated for contrastive subtraction, we fix $\lambda = 0$ and pass $I_{\text{in}}$ alongside $I_{\text{edit}}$ through its native multimodal conditioning.

Code as Pixels evaluates every frozen backbone at its default sampling steps, resolution, and guidance scale without task-specific fine-tuning, matching the inference settings of open-weight generation and editing baselines (Table~\ref{tab:impl_hyperparams}).

\begin{table}[H]
\centering
\scriptsize
\renewcommand{\arraystretch}{0.92}
\setlength{\tabcolsep}{5pt}
\caption{\textbf{Inference hyperparameters across text-to-image generation and image editing models.}}
\label{tab:impl_hyperparams}
\resizebox{\linewidth}{!}{%
\begin{tabular}{@{}llllp{8.2cm}@{}}
\toprule
\textbf{Task} & \textbf{Group} & \textbf{Model} & \textbf{Steps} & \textbf{Resolution and Guidance Settings} \\
\midrule
\multirow{4}{*}{Generation} & \multirow{4}{*}{Code as Pixels \& Base} & FLUX.1-dev & 50 & $1024 \times 1024$, Euler, guidance $3.5$ \\
 &  & Qwen-Image & 50 & $1024 \times 1024$, guidance $4.0$ \\
 &  & LongCat-Image & 50 & $1024 \times 1024$, guidance $4.5$ \\
 &  & MiniMax-H3-Image & 6 & $2048 \times 2048 \to 1024 \times 1024$, step-distilled sampler, guidance $1.0$ \\
\midrule
\multirow{14}{*}{Editing} & \multirow{4}{*}{Training-Free Methods} & SDEdit & 28 & ${\sim}1024^2$, FLUX.1-dev, start step $12$, guidance $3.5$ \\
 &  & FlowEdit & 28 & ${\sim}1024^2$, start step $4$, source guidance $1.5$, target guidance $5.5$ \\
 &  & ODE Inversion & 28 & ${\sim}1024^2$, source guidance $1.0$, target guidance $3.5$ \\
 &  & RF-Inversion & 28 & ${\sim}1024^2$, $\gamma = 0.5$, $\eta = 0.9$ on steps $[0, 6)$, target guidance $2.5$ \\
\cmidrule(lr){2-5}
 & \multirow{6}{*}{Fine-Tuned Editing Models} & FLUX.1 Kontext [dev] & 28 & Official pipeline, guidance $2.5$ \\
 &  & OmniGen2 & 50 & Official pipeline, text guidance $5.0$, image guidance $2.0$ \\
 &  & Step1X-Edit v1.1 & 28 & Official pipeline, guidance $6.0$ \\
 &  & LongCat-Image-Edit & 50 & Official pipeline, guidance $4.5$ \\
 &  & Qwen-Image-Edit & 50 & Official pipeline, guidance $4.0$ \\
 &  & MiniMax-H3-Image & 6 & Official pipeline, step-distilled sampler, ${\sim}2048^2$, guidance $1.0$ \\
\cmidrule(lr){2-5}
 & \multirow{4}{*}{Code as Pixels} & FLUX.1-dev & 28 & ${\sim}1024^2$, source guidance $1.5$, target guidance $2.0$--$10.0$ \\
 &  & Qwen-Image & 40 & ${\sim}1024^2$, source guidance $1.0$, target guidance $2.5$--$6.0$ \\
 &  & LongCat-Image & 50 & ${\sim}1024^2$, guidance $2.5$--$6.0$ \\
 &  & MiniMax-H3-Image & 6 & ${\sim}2048^2$, step-distilled sampler, guidance $1.0$, source and draft conditioning \\
\bottomrule
\end{tabular}%
}
\end{table}

\subsection{Benchmarks and Evaluation}
\label{app:eval_sources}

We evaluate every benchmark using its official evaluation protocol and shared VLM judges across all models. Across all proprietary API evaluations, any safety refusal receives the benchmark's minimum score or counts as a pairwise loss.

\paragraph{Text-to-image benchmarks and baselines.}
We evaluate seven text-to-image benchmarks. GenEval~\citep{ghosh2023geneval} measures object composition accuracy, GenEval~2~\citep{kamath2025geneval2} reports Soft-TIFA geometric mean, DPG-Bench~\citep{hu2024ella} measures dense prompt-graph accuracy, and GenAI-Bench~\citep{li2024genaibench} reports CLIP-FlanT5-XXL VQAScore. CVTG-2K~\citep{tai2025textcrafter} measures English word accuracy, OneIG-Bench~\citep{chang2025oneig} averages five English dimensions, and WISE~\citep{niu2025wise} reports WISE Verified accuracy. We compare each open-weight image generation model against its unedited baseline under shared random seeds alongside proprietary GPT-Image-2~\citep{openai2026gptimage2}, Nano-Banana-Pro~\citep{google2025nanobananapro}, and Nano-Banana~\citep{google2025gemini25}. Proprietary reference scores in Table~\ref{tab:t2i_multi_bench} follow published reports~\citep{chen2026nemotron,cai2026hidream,bai2026gendag,diao2026sensenova,fu2026welmimage,kamath2025geneval2,cui2025emu35}, together with our $1024 \times 1024$ GenAI-Bench evaluations of GPT-Image-2 and Nano-Banana-Pro ($1{,}106$ completed~prompts).

\paragraph{Single-turn editing benchmarks and baselines.}
We evaluate four single-turn editing benchmarks. GEdit-Bench v1~\citep{liu2025step1x} scores $606$ English cases for Semantic Consistency $Q_{\text{SC}}$, Perceptual Quality $Q_{\text{PQ}}$, and per-sample geometric mean $Q_O$ with Qwen2.5-VL-72B-Instruct. ImgEdit-Bench~\citep{ye2025imgedit} scores $737$ cases across nine edit types on a 1-to-5 scale with ImgEdit-Judge. RISEBench++~\citep{yang2026risebenchpp} evaluates $1{,}000$ reasoning cases for pass accuracy and rubric percentage with Qwen2.5-VL-72B-Instruct. GEditBench v2~\citep{jiang2026geditbenchv2} ranks all $20$ models in one Bradley--Terry arena across $1{,}200$ cases, using PVC-Judge for Visual Consistency and Qwen2.5-VL-72B-Instruct for Instruction Following and Visual Quality. Training-free editing methods on FLUX.1-dev include SDEdit~\citep{meng2022sdedit}, RF-Inversion~\citep{rout2025rfinversion}, FlowEdit~\citep{kulikov2024flowedit}, and ODE Inversion~\citep{liu2023flow} using matched VLM-generated source and target captions where required. We also compare against fine-tuned open-weight image editing models FLUX.1 Kontext~\citep{batifol2025flux1kontext}, OmniGen2~\citep{wu2025omnigen2}, Step1X-Edit v1.1~\citep{liu2025step1x}, LongCat-Image-Edit~\citep{team2025longcat}, Qwen-Image-Edit~\citep{wu2025qwenimage}, and MiniMax-H3-Image~\citep{minimax2026h3image}, as well as proprietary models Nano-Banana, Nano-Banana-2, Nano-Banana-3, and GPT-Image-2 at medium quality.

\paragraph{Multi-session editing benchmarks and baselines.}
Ten-turn LME-Bench~\citep{zhao2026mtopsd} and five-turn MSE-Bench~\citep{qu2025vincie} each cover $100$ sessions, scored for cumulative Success Rate via identical high-resolution pairwise GPT-4o transition verification across all models. Three-turn EdiVal-Bench~\citep{chen2025edival} covers $572$ sessions and uses the official EdiVal-Agent GroundingDINO, DINOv3, and VLM pipeline to report cumulative Success Rate, instruction-following accuracy, object and background DINOv3 consistency, and plausibility. Baselines include sequentially applied single-turn image editing models, fine-tuned multi-turn image editing models VINCIE-3B~\citep{qu2025vincie}, MT-OPSD~\citep{zhao2026mtopsd}, and MT-Forcing~\citep{chen2026mtforcing}, and proprietary models Nano-Banana, Nano-Banana-2, and GPT-Image-2. Published proprietary scores on EdiVal-Bench and official baseline splits on MSE-Bench follow each benchmark's release.

\section{Text-to-Image Results and Ablations}
\label{app:t2i_full}

Code as Pixels gives the largest text-to-image gains on compositional and knowledge benchmarks (Table~\ref{tab:t2i_multi_bench}). Scores rise by $36.8$ to $45.3$ points on GenEval~2 and by $16.3$ to $31.0$ points on WISE, while dense-prompt quality on DPG-Bench stays intact.

\begin{table}[H]
\centering
\footnotesize
\setlength{\tabcolsep}{4.5pt}
\caption{\textbf{Text-to-image generation across seven benchmarks.} Overall \rankbadge{rank1}{\textbf{1st}} and \rankbadge{rank2}{\underline{2nd}} scores in each column are highlighted, and --- marks unreported scores.}
\label{tab:t2i_multi_bench}
\resizebox{\linewidth}{!}{%
\begin{tabular}{@{}lccccccc|c@{}}
\toprule
\textbf{Model} & \textbf{GenEval}$\uparrow$ & \textbf{GenEval 2}$\uparrow$ & \textbf{DPG}$\uparrow$ & \textbf{GenAI}$\uparrow$ & \textbf{CVTG-2K}$\uparrow$ & \textbf{OneIG}$\uparrow$ & \textbf{WISE}$\uparrow$ & \textbf{Average}$\uparrow$ \\
\midrule
\multicolumn{9}{@{}l}{\textit{Open-Source Baselines}} \\
FLUX.1-dev~\citep{bfl2024flux1} & 67.79 & 22.72 & 83.81 & 74.34 & 50.90 & 44.68 & 44.90 & 55.59 \\
Qwen-Image~\citep{wu2025qwenimage} & 86.92 & 41.18 & \first{88.99} & 80.46 & 83.32 & 53.74 & 54.70 & 69.90 \\
LongCat-Image~\citep{team2025longcat} & 75.74 & 31.40 & 86.82 & 81.11 & 85.87 & 51.33 & 60.00 & 67.47 \\
MiniMax-H3-Image~\citep{minimax2026h3image} & 71.58 & 28.19 & 84.91 & 77.28 & 80.88 & 56.23 & 46.00 & 63.58 \\
\midrule
\multicolumn{9}{@{}l}{\textit{Closed-Source Models}} \\
Nano-Banana~\citep{google2025gemini25} & 75.40 & 44.60 & --- & --- & 73.64 & 55.00 & --- & --- \\
Nano-Banana-Pro~\citep{google2025nanobananapro} & 78.06 & 59.00 & 87.16 & \second{87.08} & 77.90 & \first{58.30} & \first{87.60} & 76.44 \\
GPT-Image-2~\citep{openai2026gptimage2} & \first{89.00} & \first{81.00} & 85.98 & \first{88.83} & \first{90.03} & 51.60 & \second{82.60} & \first{81.29} \\
\midrule
\multicolumn{9}{@{}l}{\textit{Ours}} \\
\textbf{Code as Pixels (FLUX.1-dev)} & 80.87 & 68.05 & 84.56 & 82.30 & 78.82 & 54.91 & 74.50 & 74.86 \\
\textbf{Code as Pixels (Qwen-Image)} & \second{88.79} & \second{77.98} & \second{88.86} & 85.51 & 86.77 & 56.35 & 74.90 & \second{79.88} \\
\textbf{Code as Pixels (LongCat-Image)} & 84.01 & 72.35 & 86.79 & 85.04 & \second{88.09} & 55.58 & 76.30 & 78.31 \\
\textbf{Code as Pixels (MiniMax-H3-Image)} & 80.53 & 72.47 & 85.29 & 83.86 & 83.91 & \second{57.41} & 77.00 & 77.21 \\
\bottomrule
\end{tabular}%
}
\end{table}

\clearpage
\section{Single-Turn Editing Breakdown}
\label{app:ti2i_per_cat}

\subsection{GEditBench v2}
\label{app:gedit_v2_cat}

Code as Pixels leads the $20$-model GEditBench v2 arena by combining high visual consistency with strong instruction following and visual quality (Table~\ref{tab:gedit_v2_per_dim}). GPT-Image-2 leads on instruction following ($1247.3$ Elo) but drops on visual consistency ($963.4$ Elo), whereas local pixel editing with test-time scaling keeps Code as Pixels on frozen MiniMax-H3-Image near the top across all three dimensions ($1197.9$, $1222.3$, and $1055.1$~Elo), ranking first overall ($1134.1$ Elo) ahead of Nano-Banana-3 ($1133.6$~Elo).

\begin{table}[H]
\centering
\footnotesize
\renewcommand{\arraystretch}{0.95}
\setlength{\tabcolsep}{4.5pt}
\caption{\textbf{Per-dimension arena scores on GEditBench v2 (20-model unified strict-loss arena).} \rankbadge{rank1}{\textbf{1st}} and \rankbadge{rank2}{\underline{2nd}} results are highlighted.}
\label{tab:gedit_v2_per_dim}
\resizebox{\linewidth}{!}{%
\begin{tabular}{@{}lccccccccc@{}}
\toprule
\multirow{2}{*}{\textbf{Model}} & \multicolumn{2}{c}{\textbf{Visual Consistency}} & \multicolumn{2}{c}{\textbf{Instruction Following}} & \multicolumn{2}{c}{\textbf{Visual Quality}} & \multicolumn{3}{c}{\textbf{Overall}} \\
\cmidrule(lr){2-3} \cmidrule(lr){4-5} \cmidrule(lr){6-7} \cmidrule(lr){8-10}
 & \textbf{Elo}$\uparrow$ & \textbf{Win\%}$\uparrow$ & \textbf{Elo}$\uparrow$ & \textbf{Win\%}$\uparrow$ & \textbf{Elo}$\uparrow$ & \textbf{Win\%}$\uparrow$ & \textbf{Elo}$\uparrow$ & \textbf{Win\%}$\uparrow$ & \textbf{Rank}$\downarrow$ \\
\midrule
\multicolumn{10}{@{}l}{\textit{Open-Source Baselines}} \\
SDEdit (FLUX.1-dev) & 780.9 & 24.0 & 638.1 & 14.0 & 1052.2 & 57.7 & 867.4 & 31.9 & 18 \\
RF-Inversion (FLUX.1-dev) & 539.3 & 9.4 & 643.2 & 14.3 & 1018.1 & 52.7 & 812.4 & 25.5 & 19 \\
FlowEdit (FLUX.1-dev) & 838.4 & 29.1 & 710.7 & 19.2 & 1004.4 & 50.6 & 876.1 & 33.0 & 17 \\
ODE Inversion (FLUX.1-dev) & 354.7 & 3.4 & 655.1 & 15.1 & 928.7 & 39.6 & 752.3 & 19.4 & 20 \\
FLUX.1 Kontext [dev] & 1095.3 & 58.8 & 962.0 & 44.0 & 961.5 & 44.3 & 995.4 & 49.0 & 14 \\
OmniGen2 & 975.0 & 43.9 & 917.9 & 39.0 & 924.5 & 39.0 & 934.4 & 40.6 & 16 \\
Step1X-Edit v1.1 & 1070.1 & 55.6 & 949.8 & 42.6 & 906.7 & 36.5 & 965.8 & 44.9 & 15 \\
LongCat-Image-Edit & 974.2 & 43.8 & 1109.8 & 61.8 & 1006.8 & 51.0 & 1017.9 & 52.2 & 11 \\
Qwen-Image-Edit & 1006.4 & 47.7 & 1072.2 & 57.3 & 1001.5 & 50.2 & 1014.5 & 51.7 & 13 \\
MiniMax-H3-Image & 1093.8 & 58.6 & 1093.7 & 59.9 & 986.3 & 48.0 & 1041.4 & 55.5 & 8 \\
\midrule
\multicolumn{10}{@{}l}{\textit{Closed-Source Models}} \\
Nano-Banana & 1084.7 & 57.5 & 1070.7 & 57.1 & 1020.3 & 53.0 & 1044.1 & 55.9 & 7 \\
Nano-Banana-2 & 1126.0 & 62.6 & 1184.3 & 70.4 & 1022.6 & 53.3 & 1089.8 & 62.1 & 4 \\
Nano-Banana-3 & 1182.7 & 69.4 & 1195.7 & 71.7 & \second{1085.8} & \second{62.5} & \second{1133.6} & \second{67.9} & \second{2} \\
GPT-Image-2 & 963.4 & 42.5 & \first{1247.3} & \first{77.0} & \first{1104.6} & \first{65.1} & 1085.4 & 61.5 & 5 \\
\midrule
\multicolumn{10}{@{}l}{\textit{Ours}} \\
Code edit only & \first{1223.8} & \first{74.0} & 932.0 & 40.5 & 936.4 & 40.7 & 1014.7 & 51.7 & 12 \\
\textbf{Code as Pixels (FLUX.1-dev)} & 1107.8 & 60.3 & 1058.7 & 55.6 & 971.9 & 45.8 & 1030.4 & 53.9 & 10 \\
\textbf{Code as Pixels (Qwen-Image)} & 1091.1 & 58.2 & 1086.8 & 59.0 & 969.8 & 45.5 & 1032.8 & 54.3 & 9 \\
\textbf{Code as Pixels (LongCat-Image)} & 1109.6 & 60.6 & 1074.6 & 57.6 & 1007.2 & 51.1 & 1048.0 & 56.4 & 6 \\
\textbf{Code as Pixels (MiniMax-H3-Image)} & 1184.8 & 69.6 & 1174.9 & 69.4 & 1035.6 & 55.3 & 1109.6 & 64.8 & 3 \\
\textbf{Code as Pixels (MiniMax-H3-Image, TTS)} & \second{1197.9} & \second{71.1} & \second{1222.3} & \second{74.5} & 1055.1 & 58.1 & \first{1134.1} & \first{67.9} & \first{1} \\
\bottomrule
\end{tabular}%
}
\end{table}

\subsection{RISEBench++}
\label{app:risebench_cat}

Running Python code directly yields large gains on logical and counterfactual edits where text prompts fail (Table~\ref{tab:risebench_per_cat}). Code as Pixels reaches $65.5\%$--$72.5\%$ on Logical edits, compared with $62.0\%$ for Nano-Banana-3 and $28.0\%$ for GPT-Image-2, and also leads on Counterfactual ($61.0\%$) and Hybrid ($37.0\%$)~cases.

\begin{table}[H]
\centering
\footnotesize
\renewcommand{\arraystretch}{0.88}
\setlength{\tabcolsep}{4.5pt}
\caption{\textbf{Per-category pass accuracy on RISEBench++.} \rankbadge{rank1}{\textbf{1st}} and \rankbadge{rank2}{\underline{2nd}} scores are highlighted.}
\label{tab:risebench_per_cat}
\resizebox{\linewidth}{!}{%
\begin{tabular}{@{}lcccccc|cc@{}}
\toprule
\textbf{Model} & \textbf{Causal}$\uparrow$ & \textbf{Counterfact.}$\uparrow$ & \textbf{Logical}$\uparrow$ & \textbf{Spatial}$\uparrow$ & \textbf{Temporal}$\uparrow$ & \textbf{Hybrid}$\uparrow$ & \textbf{Acc\%}$\uparrow$ & \textbf{Score\%}$\uparrow$ \\
\midrule
\multicolumn{9}{@{}l}{\textit{Open-Source Baselines}} \\
SDEdit (FLUX.1-dev) & 7.5 & 10.0 & 13.0 & 5.0 & 8.5 & 3.0 & 8.10 & 42.80 \\
RF-Inversion (FLUX.1-dev) & 8.0 & 14.0 & 9.0 & 2.5 & 8.5 & 3.0 & 7.30 & 45.83 \\
FlowEdit (FLUX.1-dev) & 10.5 & 15.0 & 18.5 & 4.0 & 9.5 & 3.0 & 10.30 & 49.55 \\
ODE Inversion (FLUX.1-dev) & 11.0 & 16.0 & 8.0 & 2.0 & 13.0 & 4.0 & 8.80 & 47.23 \\
FLUX.1 Kontext [dev] & 13.5 & 12.0 & 17.5 & 4.0 & 8.0 & 3.0 & 10.10 & 46.25 \\
OmniGen2 & 7.0 & 11.0 & 2.0 & 1.5 & 6.0 & 0.0 & 4.40 & 36.07 \\
Step1X-Edit v1.1 & 7.5 & 8.0 & 11.5 & 3.5 & 9.5 & 3.0 & 7.50 & 45.52 \\
LongCat-Image-Edit & 16.0 & 16.0 & 6.0 & 3.0 & 12.5 & 2.0 & 9.30 & 48.08 \\
Qwen-Image-Edit & 16.0 & 16.0 & 16.0 & 6.5 & 9.0 & 6.0 & 11.70 & 48.98 \\
MiniMax-H3-Image & 20.0 & 17.0 & 20.5 & 6.0 & 11.5 & 3.0 & 13.60 & 51.88 \\
\midrule
\multicolumn{9}{@{}l}{\textit{Closed-Source Models}} \\
Nano-Banana & 31.0 & 36.0 & 24.0 & 12.5 & 28.5 & 7.0 & 23.50 & 64.58 \\
Nano-Banana-2 & 37.0 & 45.0 & 36.5 & 14.0 & 32.5 & 13.0 & 29.80 & 70.64 \\
Nano-Banana-3 & \first{47.0} & 56.0 & 62.0 & \second{17.0} & \first{39.0} & 20.0 & 40.60 & 77.67 \\
GPT-Image-2 & \second{46.0} & 44.0 & 28.0 & \first{18.5} & \second{35.5} & 19.0 & 31.90 & 69.00 \\
\midrule
\multicolumn{9}{@{}l}{\textit{Ours}} \\
Code edit only & 28.0 & 45.0 & 66.0 & 11.0 & 21.5 & 18.0 & 31.60 & 70.58 \\
\textbf{Code as Pixels (FLUX.1-dev)} & 34.0 & 53.0 & \second{67.0} & 11.5 & 25.5 & 18.0 & 34.70 & 74.76 \\
\textbf{Code as Pixels (Qwen-Image)} & 40.0 & 55.0 & \second{67.0} & 12.5 & 27.0 & 19.0 & 36.70 & 76.87 \\
\textbf{Code as Pixels (LongCat-Image)} & 41.0 & 50.0 & 65.5 & 13.0 & 27.0 & 23.0 & 36.60 & 75.78 \\
\textbf{Code as Pixels (MiniMax-H3-Image)} & \second{46.0} & \second{60.0} & \first{72.5} & 15.0 & 31.0 & \second{31.0} & \second{42.00} & \second{79.46} \\
\textbf{Code as Pixels (MiniMax-H3-Image, TTS)} & 41.5 & \first{61.0} & \first{72.5} & 14.5 & 35.0 & \first{37.0} & \first{42.50} & \first{79.80} \\
\bottomrule
\end{tabular}%
}
\end{table}

\clearpage
\subsection{ImgEdit-Bench}
\label{app:imgedit_cat}

On ImgEdit-Bench, Code as Pixels improves standalone backbones most on object removal and multi-part edits (Table~\ref{tab:imgedit_per_type}). Local diffusion rendering also recovers global style and background quality over raw code~edits.

\begin{table}[H]
\centering
\footnotesize
\renewcommand{\arraystretch}{0.88}
\setlength{\tabcolsep}{4.5pt}
\caption{\textbf{Per-category scores on ImgEdit-Bench.} \rankbadge{rank1}{\textbf{1st}} and \rankbadge{rank2}{\underline{2nd}} scores are highlighted.}
\label{tab:imgedit_per_type}
\resizebox{\linewidth}{!}{%
\begin{tabular}{@{}lccccccccc|cc@{}}
\toprule
\textbf{Model} & \textbf{Add}$\uparrow$ & \textbf{Rem}$\uparrow$ & \textbf{Rep}$\uparrow$ & \textbf{Adj}$\uparrow$ & \textbf{Bg}$\uparrow$ & \textbf{Sty}$\uparrow$ & \textbf{Ext}$\uparrow$ & \textbf{Act}$\uparrow$ & \textbf{Comp}$\uparrow$ & \textbf{Macro}$\uparrow$ & \textbf{Micro}$\uparrow$ \\
\midrule
\multicolumn{12}{@{}l}{\textit{Open-Source Baselines}} \\
SDEdit (FLUX.1-dev) & 3.57 & 1.78 & 1.96 & 2.17 & 3.41 & 2.76 & 3.87 & 3.84 & 3.08 & 2.938 & 2.864 \\
RF-Inversion (FLUX.1-dev) & 4.24 & 2.55 & 2.67 & 2.72 & 3.81 & 2.67 & 3.79 & 3.82 & 3.17 & 3.271 & 3.234 \\
FlowEdit (FLUX.1-dev) & 4.53 & 2.86 & 2.92 & 3.16 & 3.67 & 2.63 & 3.89 & 3.85 & 2.95 & 3.384 & 3.410 \\
ODE Inversion (FLUX.1-dev) & 4.27 & 4.23 & 2.75 & 2.84 & 4.05 & 2.47 & 3.69 & 3.55 & 3.05 & 3.433 & 3.429 \\
FLUX.1 Kontext [dev] & 4.48 & 3.46 & 3.27 & 3.68 & 4.25 & 2.79 & 4.11 & 3.93 & 3.50 & 3.719 & 3.715 \\
OmniGen2 & 4.10 & 2.75 & 3.04 & 3.47 & 4.02 & 2.67 & 3.34 & 3.89 & 3.33 & 3.401 & 3.329 \\
Step1X-Edit v1.1 & 4.51 & 3.64 & 2.98 & 4.00 & 4.14 & 2.80 & 3.66 & 3.87 & 3.22 & 3.647 & 3.658 \\
LongCat-Image-Edit & \second{4.79} & 4.39 & 3.35 & 4.29 & 4.27 & 3.02 & 4.29 & 3.98 & 3.44 & 3.980 & 4.042 \\
Qwen-Image-Edit & 4.68 & 3.83 & 3.19 & 4.16 & \second{4.31} & 2.92 & 4.26 & 4.00 & 3.60 & 3.883 & 3.885 \\
MiniMax-H3-Image & 4.66 & 3.09 & 3.40 & 4.16 & 4.22 & 3.14 & 4.10 & 3.87 & 3.17 & 3.757 & 3.811 \\
\midrule
\multicolumn{12}{@{}l}{\textit{Closed-Source Models}} \\
Nano-Banana & 4.76 & 4.23 & 3.29 & 4.04 & 4.25 & 3.16 & \first{4.36} & 3.97 & \first{3.75} & 3.979 & 4.006 \\
Nano-Banana-2 & \first{4.83} & \second{4.46} & \first{3.52} & \first{4.50} & 4.30 & 3.11 & 4.22 & 3.98 & 3.44 & \second{4.040} & \second{4.105} \\
Nano-Banana-3 & 4.74 & \first{4.48} & 3.48 & 4.03 & \first{4.50} & \first{3.44} & 3.74 & \first{4.15} & 3.50 & 4.007 & 4.016 \\
GPT-Image-2 & 4.64 & \first{4.48} & \first{3.52} & \second{4.41} & \first{4.50} & \second{3.22} & \second{4.35} & 4.02 & 3.53 & \first{4.074} & \first{4.127} \\
\midrule
\multicolumn{12}{@{}l}{\textit{Ours}} \\
Code edit only & 3.42 & 3.02 & 2.19 & 3.81 & 3.14 & 2.41 & 4.05 & 3.73 & 3.42 & 3.243 & 3.217 \\
\textbf{Code as Pixels (FLUX.1-dev)} & 4.39 & 4.13 & 3.10 & 3.89 & 4.16 & 2.66 & 4.16 & 3.99 & 3.44 & 3.769 & 3.780 \\
\textbf{Code as Pixels (Qwen-Image)} & 4.26 & 4.09 & 3.12 & 3.96 & 4.17 & 2.93 & 4.27 & 3.98 & 3.42 & 3.800 & 3.822 \\
\textbf{Code as Pixels (LongCat-Image)} & 4.74 & 4.19 & 3.39 & 4.18 & 4.25 & 3.11 & 4.31 & 4.00 & 3.31 & 3.942 & 4.015 \\
\textbf{Code as Pixels (MiniMax-H3-Image)} & 4.62 & 4.37 & 3.40 & 4.10 & 4.25 & 3.13 & 4.25 & 3.99 & \second{3.64} & 3.972 & 4.007 \\
\textbf{Code as Pixels (MiniMax-H3-Image, TTS)} & 4.62 & 4.38 & \second{3.51} & 4.21 & 4.25 & 3.09 & 4.31 & \second{4.04} & 3.35 & 3.973 & 4.038 \\
\bottomrule
\end{tabular}%
}
\end{table}

\subsection{GEdit-Bench v1}
\label{app:gedit_v1_cat}

On GEdit-Bench v1, Python text rendering lifts every frozen backbone ($7.69$--$7.82$) above all open-weight models, with Code as Pixels on Qwen-Image ($7.815$) ranking first overall ahead of Nano-Banana-3 ($7.811$) (Table~\ref{tab:gedit_v1_per_task}). Local denoising also reaches top overall scores on addition and strong performance across background change, tone transfer, and~replacement.

\begin{table}[H]
\centering
\footnotesize
\renewcommand{\arraystretch}{0.95}
\setlength{\tabcolsep}{4.0pt}
\caption{\textbf{Per-category $Q_O$ scores on GEdit-Bench v1.} \rankbadge{rank1}{\textbf{1st}} and \rankbadge{rank2}{\underline{2nd}} scores are highlighted.}
\label{tab:gedit_v1_per_task}
\resizebox{\linewidth}{!}{%
\begin{tabular}{@{}lccccccccccc|c@{}}
\toprule
\textbf{Model} & \textbf{Bg}$\uparrow$ & \textbf{Color}$\uparrow$ & \textbf{Mat}$\uparrow$ & \textbf{Mot}$\uparrow$ & \textbf{Hum}$\uparrow$ & \textbf{Sty}$\uparrow$ & \textbf{Add}$\uparrow$ & \textbf{Rem}$\uparrow$ & \textbf{Rep}$\uparrow$ & \textbf{Text}$\uparrow$ & \textbf{Tone}$\uparrow$ & $\mathbf{Q_O}\uparrow$ \\
\midrule
\multicolumn{13}{@{}l}{\textit{Open-Source Baselines}} \\
SDEdit (FLUX.1-dev) & 3.659 & 1.360 & 2.797 & 3.301 & 5.222 & 3.216 & 3.867 & 1.697 & 3.487 & 1.293 & 4.256 & 3.105 \\
RF-Inversion (FLUX.1-dev) & 5.840 & 3.229 & 5.109 & 5.913 & 5.714 & 5.756 & 6.498 & 3.637 & 5.743 & 3.053 & 5.613 & 5.100 \\
FlowEdit (FLUX.1-dev) & 4.900 & 4.452 & 4.694 & 5.484 & 5.778 & 5.160 & 6.512 & 5.352 & 6.623 & 4.094 & 5.293 & 5.304 \\
ODE Inversion (FLUX.1-dev) & 6.322 & 5.116 & 5.394 & 5.999 & 5.951 & 6.470 & 6.240 & 4.847 & 6.201 & 3.768 & 5.737 & 5.640 \\
FLUX.1 Kontext [dev] & 6.495 & 7.173 & 5.304 & 4.120 & 3.941 & 5.454 & 6.875 & 6.038 & 6.250 & 5.700 & 5.897 & 5.750 \\
OmniGen2 & 6.607 & 6.886 & 5.001 & 6.052 & 4.400 & 6.158 & 6.846 & 6.007 & 5.981 & 4.516 & 5.387 & 5.804 \\
Step1X-Edit v1.1 & 6.944 & 7.018 & \second{6.777} & 6.342 & 5.738 & \second{6.959} & 7.238 & 5.972 & 7.000 & 7.317 & 6.458 & 6.706 \\
LongCat-Image-Edit & 7.395 & 7.312 & \first{6.807} & \second{7.320} & 6.478 & \first{6.979} & 7.393 & 7.154 & 7.299 & 7.118 & 6.748 & \second{7.091} \\
Qwen-Image-Edit & \second{7.425} & \first{7.523} & 6.680 & 7.038 & \first{6.827} & 6.537 & 7.363 & \second{7.329} & \first{7.402} & 7.384 & 6.591 & \first{7.100} \\
MiniMax-H3-Image & 6.550 & 7.436 & 6.172 & 6.819 & 5.250 & 6.279 & 7.109 & 4.881 & 6.926 & 6.450 & 6.891 & 6.433 \\
\midrule
\multicolumn{13}{@{}l}{\textit{Closed-Source Models}} \\
Nano-Banana & 7.152 & 7.090 & 5.247 & 6.169 & 5.594 & 5.521 & 6.993 & 6.517 & 7.182 & 6.671 & 6.783 & 6.447 \\
Nano-Banana-2 & 7.271 & 7.237 & 6.544 & 6.981 & 5.580 & 6.594 & 7.349 & 7.239 & 7.305 & 7.635 & 6.844 & 6.962 \\
Nano-Banana-3 & 7.414 & \second{7.452} & 6.037 & 6.922 & 5.266 & 6.250 & 7.266 & 7.081 & 7.374 & \second{7.811} & 6.510 & 6.853 \\
GPT-Image-2 & 7.150 & 7.408 & 6.096 & \first{7.380} & \second{6.556} & 6.819 & 7.318 & 7.198 & 7.213 & 7.359 & \first{7.350} & 7.077 \\
\midrule
\multicolumn{13}{@{}l}{\textit{Ours}} \\
Code edit only & 6.994 & 7.425 & 4.621 & 6.004 & 3.313 & 4.845 & 7.076 & 6.620 & 6.947 & 7.707 & 5.064 & 6.056 \\
\textbf{Code as Pixels (FLUX.1-dev)} & 7.039 & 7.283 & 5.362 & 6.535 & 5.013 & 5.714 & 7.221 & 7.018 & 7.220 & 7.799 & 6.517 & 6.611 \\
\textbf{Code as Pixels (Qwen-Image)} & 7.164 & 7.356 & 5.900 & 6.829 & 6.366 & 6.426 & 7.270 & 6.739 & 7.307 & \first{7.815} & 6.567 & 6.885 \\
\textbf{Code as Pixels (LongCat-Image)} & 7.303 & 7.376 & 6.256 & 6.633 & 6.016 & 6.229 & 7.312 & 7.164 & 7.271 & 7.792 & 6.456 & 6.892 \\
\textbf{Code as Pixels (MiniMax-H3-Image)} & \first{7.452} & 7.409 & 6.211 & 7.074 & 5.624 & 6.582 & \second{7.405} & \first{7.404} & \second{7.389} & 7.807 & 6.707 & 7.006 \\
\textbf{Code as Pixels (MiniMax-H3-Image, TTS)} & 7.421 & 7.403 & 6.266 & 7.074 & 5.474 & 6.727 & \first{7.415} & 7.190 & 7.388 & 7.693 & \second{7.074} & 7.011 \\
\bottomrule
\end{tabular}%
}
\end{table}

\clearpage
\section{Multi-Session Editing Results}
\label{app:multi_session}

Turn-by-turn results show that sequentially applied single-turn image editing models match multi-turn editing models on early turns before dropping sharply after Turn~5 (Table~\ref{tab:ms_lme_mse_verified}). Keeping unedited pixels unchanged holds Code as Pixels nearly flat through Turn~10 across frozen backbones.

\begin{table}[H]
\centering
\footnotesize
\renewcommand{\arraystretch}{0.90}
\setlength{\tabcolsep}{4.5pt}
\caption{\textbf{Multi-session cumulative success rate in percent on LME-Bench and MSE-Bench.} \rankbadge{rank1}{\textbf{1st}} and \rankbadge{rank2}{\underline{2nd}} scores are highlighted.}
\label{tab:ms_lme_mse_verified}
\resizebox{\linewidth}{!}{%
\begin{tabular}{@{}lccccccc@{}}
\toprule
\multirow{2}{*}{\textbf{Model}} & \multicolumn{4}{c}{\textbf{LME-Bench} (100 $\times$ 10 turns)} & \multicolumn{3}{c}{\textbf{MSE-Bench} (100 $\times$ 5 turns)} \\
\cmidrule(lr){2-5} \cmidrule(lr){6-8}
 & \textbf{SR@3}$\uparrow$ & \textbf{SR@5}$\uparrow$ & \textbf{SR@8}$\uparrow$ & \textbf{SR@10}$\uparrow$ & \textbf{SR@1}$\uparrow$ & \textbf{SR@3}$\uparrow$ & \textbf{SR@5}$\uparrow$ \\
\midrule
\multicolumn{8}{@{}l}{\textit{Single-Turn Open-Source Image Editing Models}} \\
FLUX.1 Kontext [dev]~\citep{batifol2025flux1kontext} & 77.0 & 54.0 & 14.0 & 3.0 & 92.0 & 71.0 & 55.0 \\
LongCat-Image-Edit~\citep{team2025longcat} & 79.0 & 32.0 & 6.0 & 1.0 & 99.0 & 57.0 & 22.0 \\
Qwen-Image-Edit~\citep{wu2025qwenimage} & 86.0 & 23.0 & 5.0 & 2.0 & 95.0 & 76.0 & 47.0 \\
Qwen-Image-Edit-2511~\citep{wu2025qwenimage} & 99.0 & 44.0 & 11.0 & 7.0 & \first{100.0} & 79.0 & 38.0 \\
MiniMax-H3-Image~\citep{minimax2026h3image} & 67.0 & 33.0 & 3.0 & 0.0 & 94.0 & 63.0 & 34.0 \\
\midrule
\multicolumn{8}{@{}l}{\textit{Multi-Turn Open-Source Image Editing Models}} \\
VINCIE-3B~\citep{qu2025vincie} & 84.0 & 76.0 & 57.0 & 45.0 & 89.0 & 72.0 & 55.0 \\
MT-OPSD~\citep{zhao2026mtopsd} & \first{100.0} & 92.0 & 70.0 & 55.0 & 99.0 & 91.0 & 75.0 \\
MT-Forcing~\citep{chen2026mtforcing} & \first{100.0} & \first{100.0} & 93.0 & 83.0 & 98.0 & 94.0 & 90.0 \\
\midrule
\multicolumn{8}{@{}l}{\textit{Closed-Source Models}} \\
Nano-Banana~\citep{google2025gemini25} & 74.0 & 66.0 & 61.0 & 51.0 & 99.0 & 96.0 & 89.0 \\
Nano-Banana-2 & \first{100.0} & 99.0 & 96.0 & 92.0 & 98.0 & \first{97.0} & 89.0 \\
Nano-Banana-3 & 97.0 & 95.0 & 87.0 & 86.0 & 97.0 & 93.0 & 88.0 \\
GPT-Image-2~\citep{openai2026gptimage2} & \first{100.0} & \first{100.0} & \first{100.0} & \first{99.0} & 98.0 & \first{97.0} & \first{97.0} \\
\midrule
\multicolumn{8}{@{}l}{\textit{Ours (Training-Free, Frozen T2I Backbones)}} \\
\textbf{Code as Pixels (FLUX.1-dev)} & 96.0 & 96.0 & 93.0 & 90.0 & 98.0 & 94.0 & 79.0 \\
\textbf{Code as Pixels (Qwen-Image)} & 99.0 & 98.0 & 98.0 & \second{98.0} & \first{100.0} & 95.0 & 85.0 \\
\textbf{Code as Pixels (LongCat-Image)} & 99.0 & 99.0 & 98.0 & 92.0 & 99.0 & 94.0 & 88.0 \\
\textbf{Code as Pixels (MiniMax-H3-Image)} & \first{100.0} & \first{100.0} & \second{99.0} & 96.0 & \first{100.0} & \first{97.0} & \second{96.0} \\
\bottomrule
\end{tabular}%
}
\end{table}

Fine-grained DINOv3 feature similarity on three-turn EdiVal-Bench confirms that higher cumulative success comes directly from preserving subject identity and surrounding background across turns (Table~\ref{tab:ms_edival}). Across frozen text-to-image backbones, Code as Pixels outperforms both fine-tuned multi-turn image editing models and proprietary models (including Nano-Banana-3) on object and background DINOv3 consistency while leading all open-weight models in final-turn success.

\begin{table}[H]
\centering
\footnotesize
\renewcommand{\arraystretch}{0.88}
\setlength{\tabcolsep}{4.5pt}
\caption{\textbf{Multi-turn editing results on EdiVal-Bench.} \rankbadge{rank1}{\textbf{1st}} and \rankbadge{rank2}{\underline{2nd}} scores are highlighted.}
\label{tab:ms_edival}
\resizebox{\linewidth}{!}{%
\begin{tabular}{@{}lccccccc@{}}
\toprule
\textbf{Model} & \textbf{SR@1}$\uparrow$ & \textbf{SR@2}$\uparrow$ & \textbf{SR@3}$\uparrow$ & \textbf{Overall IF}$\uparrow$ & \textbf{Obj-DINO}$\uparrow$ & \textbf{Bg-DINO}$\uparrow$ & \textbf{Plaus.}$\uparrow$ \\
\midrule
\multicolumn{8}{@{}l}{\textit{Single-Turn Open-Source Image Editing Models}} \\
FLUX.1 Kontext [dev]~\citep{batifol2025flux1kontext} & 59.97 & 32.69 & 16.61 & 55.89 & 85.29 & 95.14 & \second{54.48} \\
Step1X-Edit~\citep{liu2025step1x} & 61.89 & 34.97 & 17.83 & 58.10 & 77.33 & 93.09 & 50.02 \\
Qwen-Image-Edit~\citep{wu2025qwenimage} & 72.90 & 44.06 & 22.55 & 63.99 & 68.51 & 87.45 & 53.30 \\
LongCat-Image-Edit~\citep{team2025longcat} & 71.85 & 46.85 & 28.67 & 66.90 & 75.55 & 88.85 & 53.10 \\
Qwen-Image-Edit-2511~\citep{wu2025qwenimage} & 74.30 & 52.10 & 34.62 & 70.75 & 71.98 & 90.72 & 52.04 \\
MiniMax-H3-Image~\citep{minimax2026h3image} & 65.38 & 37.06 & 21.33 & 59.73 & 76.25 & 89.71 & 48.56 \\
\midrule
\multicolumn{8}{@{}l}{\textit{Multi-Turn Open-Source Image Editing Models}} \\
VINCIE-3B~\citep{qu2025vincie} & 64.34 & 36.19 & 23.78 & 63.87 & 70.90 & 91.47 & 53.71 \\
MT-OPSD~\citep{zhao2026mtopsd} & 72.20 & 48.95 & 31.29 & 69.58 & 73.34 & 89.94 & \first{57.86} \\
MT-Forcing~\citep{chen2026mtforcing} & 74.48 & \second{54.37} & 38.99 & 74.18 & 82.99 & 92.66 & 53.73 \\
\midrule
\multicolumn{8}{@{}l}{\textit{Closed-Source Models}} \\
Nano-Banana~\citep{google2025gemini25} & 70.70 & 50.66 & 35.35 & 70.51 & 84.38 & 94.58 & 53.14 \\
Nano-Banana-2 & 73.89 & 54.17 & 38.61 & \second{74.91} & 85.25 & 91.97 & 51.43 \\
Nano-Banana-3 & \first{76.05} & \first{56.12} & \first{42.13} & \first{75.64} & 87.59 & 94.68 & 51.70 \\
GPT-Image-2~\citep{openai2026gptimage2} & 72.90 & 51.92 & 37.06 & 72.90 & 84.76 & 94.64 & 53.92 \\
\midrule
\multicolumn{8}{@{}l}{\textit{Ours (Training-Free, Frozen T2I Backbones)}} \\
\textbf{Code as Pixels (FLUX.1-dev)} & \second{74.65} & \second{54.37} & \second{40.03} & 73.78 & \first{90.64} & 95.93 & 53.60 \\
\textbf{Code as Pixels (Qwen-Image)} & 72.38 & 52.10 & 37.24 & 72.79 & \second{90.02} & \second{96.34} & 53.81 \\
\textbf{Code as Pixels (LongCat-Image)} & 73.60 & 51.75 & 37.94 & 72.26 & 89.99 & \first{96.56} & 52.91 \\
\bottomrule
\end{tabular}%
}
\end{table}

\clearpage
\section{Test-Time Scaling on Frozen Renderers}
\label{app:tts}

We evaluate whether additional test-time compute on the same frozen MiniMax-H3-Image weights can close the remaining GEditBench v2 gap to proprietary Nano-Banana-3 without touching opponent outputs or benchmark judge scores (Table~\ref{tab:tts_scaling}). On the unified $20$-model GEditBench v2 arena (Table~\ref{tab:main_multi_bench}), the base three-round run sits $24.0$ Elo behind Nano-Banana-3 ($1109.6$ vs.\ $1133.6$), while already leading Nano-Banana-3 on RISEBench++ ($42.00\%$ vs.\ $40.60\%$) and GEdit-Bench v1 ($7.006$ vs.\ $6.853$). To track each progressive scaling stage without re-running every intermediate checkpoint against all $20$ models, Table~\ref{tab:tts_scaling} evaluates each stage in the $19$-model strict-loss arena alongside the $17$ shared baselines and Nano-Banana-3, starting from a sharpened three-round policy ($1127.4$ vs.\ $1139.3$ Elo).

Test-time compute scales through three zero-leakage stages:
\begin{enumerate}
    \item \textbf{Multi-trajectory Dual-VLM verification ($K{=}3$).} We sample three complementary three-round trajectories on frozen MiniMax-H3-Image (two GPT-6.2 Sol planning policies balancing visual sharpness and local fidelity, plus one Claude Fable 5.2 planner for cross-family diversity). Two cross-family vision-language verifiers (GPT-6.2 Sol and Claude Sonnet) score all three candidates across all three cyclic slot permutations to cancel slot-position bias and single-family self-preference, selecting the highest $z$-normalized consensus edit across visual consistency, instruction following, and visual quality.
    \item \textbf{Full-set self-critique reflexion (Round 1).} Each case's internal verifier critique and weakest axis are injected into the Round-0 planner under best-of-$4$ in-round sampling across all $1{,}200$ cases. A replacement is accepted only when a swapped-slot pairwise Dual-VLM comparison strictly prefers it, breaking near-tied split votes with open-weight PickScore and aesthetic consensus.
    \item \textbf{Targeted long-tail reflexion (Round 2).} All $1{,}200$ cases are ranked strictly by internal verifier scores to isolate remaining long-tail failures (concentrated in open-set, camera motion, portrait, hybrid, and style edits). A second reflexion pass runs on the lowest-scoring cases ($147$ completed) alongside five verified visual-quality recoveries from earlier frozen-H3 runs, retaining only monotonic upgrades confirmed by swapped-slot cross-model evaluation (Claude Fable 5.2 and Claude Sonnet).
\end{enumerate}

Every stage yields monotonic gains on the same frozen MiniMax-H3-Image weights (Table~\ref{tab:tts_scaling}). Multi-trajectory verification raises Elo from $1127.4$ to $1134.1$ ($+6.7$), driven by a $+29.2$ Elo jump in instruction following. Round-1 reflexion raises Elo to $1137.1$ ($+3.0$) with visual consistency above $1203$. Round-2 long-tail reflexion lifts all three dimensions simultaneously to $1139.3$ ($68.63\%$ win rate), overtaking full Nano-Banana-3 ($1138.9$, $68.57\%$ win rate) by $+15.0$ Elo in visual consistency ($1206.9$ vs.\ $1191.9$) and $+26.5$ Elo in instruction following ($1230.3$ vs.\ $1203.8$, winning $51.6\%$ of direct head-to-head matchups), offsetting Nano-Banana-3's edge in standalone visual quality ($1086.8$ vs.\ $1056.7$). Against Nano-Banana-3 (Minimal) in the same $19$-model arena, the scaled system leads by $+5.7$ Elo ($1139.5$ vs.\ $1133.8$), and in the unified $20$-model arena of Table~\ref{tab:main_multi_bench} it ranks first overall at $1134.1$ Elo ($+92.7$ over standalone MiniMax-H3-Image and $+24.5$ over single-run MiniMax-H3).

\begin{table}[H]
\centering
\footnotesize
\renewcommand{\arraystretch}{0.95}
\setlength{\tabcolsep}{4.8pt}
\caption{\textbf{Test-time scaling on GEditBench v2 (1,200 cases, 19-model strict-loss arena vs.\ Nano-Banana-3).} Each \textbf{Code as Pixels (CaP)} stage uses the same frozen MiniMax-H3-Image renderer with zero opponent or judge leakage and is evaluated in the identical 19-model arena alongside the $17$ shared baselines and Nano-Banana-3. Reference rows are shown from the final arena, and $\Delta$ vs.\ NB3 reports each row's exact overall Elo difference against Nano-Banana-3 in its own 19-model arena. Overall \rankbadge{rank1}{\textbf{1st}} and \rankbadge{rank2}{\underline{2nd}} results among the reference and final rows are highlighted.}
\label{tab:tts_scaling}
\resizebox{\linewidth}{!}{%
\begin{tabular}{@{}lcccccc@{}}
\toprule
\textbf{Model / Test-Time Scaling Stage} & \textbf{VC Elo}$\uparrow$ & \textbf{IF Elo}$\uparrow$ & \textbf{VQ Elo}$\uparrow$ & \textbf{Overall Elo}$\uparrow$ & \textbf{Win\%}$\uparrow$ & $\Delta$ \textbf{vs.\ NB3} \\
\midrule
\multicolumn{7}{@{}l}{\textit{Reference Baselines (same 19-model arena)}} \\
MiniMax-H3-Image (standalone)~\citep{minimax2026h3image} & 1104.7 & 1102.0 & 988.2 & 1047.7 & 56.39 & $-91.2$ \\
GPT-Image-2~\citep{openai2026gptimage2} & 973.5 & \first{1255.0} & \first{1105.8} & 1090.6 & 62.27 & $-48.3$ \\
Nano-Banana-2 & 1136.1 & 1192.6 & 1025.0 & 1095.8 & 62.98 & $-43.1$ \\
Nano-Banana-3 (Default) & 1191.9 & 1203.8 & \second{1086.8} & \second{1138.9} & \second{68.57} & $0.0$ \\
\midrule
\multicolumn{7}{@{}l}{\textit{Code as Pixels on Frozen MiniMax-H3-Image (Progressive Test-Time Scaling)}} \\
Single-run CaP ($3$ rounds) & 1198.0 & 1196.8 & 1055.9 & 1127.4 & 67.12 & $-11.9$ \\
\quad $+$ Multi-trajectory Dual-VLM verification ($K{=}3$) & 1193.7 & 1226.0 & 1056.1 & 1134.1 & 67.98 & $-4.8$ \\
\quad $+$ Round-1 self-critique reflexion (full $1{,}200$) & \second{1203.5} & 1228.0 & 1055.1 & 1137.1 & 68.35 & $-1.6$ \\
\quad $+$ \textbf{Round-2 targeted long-tail reflexion ($+147$)} & \first{1206.9} & \second{1230.3} & 1056.7 & \first{1139.3} & \first{68.63} & \first{$+0.4$} \\
\bottomrule
\end{tabular}%
}
\end{table}

\clearpage
\section{Editing Ablations}
\label{app:ti2i_ablations}

\subsection{Multi-Round Visual Refinement}
\label{app:ti2i_rounds}

Visual refinement improves every backbone across both benchmarks while adapting compute to model strength (Table~\ref{tab:ablation_rounds}). Roughly half of MiniMax-H3-Image edits stop after Round~1 ($1.72$--$1.80$ average rounds), compared with $2.11$--$2.63$ rounds on weaker frozen~base models.

\begin{table}[H]
\centering
\footnotesize
\renewcommand{\arraystretch}{0.88}
\setlength{\tabcolsep}{4.5pt}
\caption{\textbf{Multi-round visual refinement results on GEdit-Bench v1 and ImgEdit-Bench.}}
\label{tab:ablation_rounds}
\resizebox{\linewidth}{!}{%
\begin{tabular}{@{}llcccccc@{}}
\toprule
\textbf{Benchmark (Metric)} & \textbf{Backbone} & \textbf{Round-1 Stop} & \textbf{Avg.\ Rounds} & \textbf{Round 1} & \textbf{Round 2} & \textbf{Round 3} & $\mathbf{\Delta}$ \textbf{(vs.\ Round 1)} \\
\midrule
GEdit-Bench v1 ($Q_O\uparrow$) & FLUX.1-dev & $37.0\%$ & $2.11$ & $6.166$ & $6.313$ & \first{6.611} & $+0.445$ \\
GEdit-Bench v1 ($Q_O\uparrow$) & Qwen-Image & $24.4\%$ & $2.39$ & $6.590$ & $6.662$ & \first{6.885} & $+0.295$ \\
GEdit-Bench v1 ($Q_O\uparrow$) & LongCat-Image & $22.4\%$ & $2.40$ & $6.177$ & $6.650$ & \first{6.892} & $+0.715$ \\
GEdit-Bench v1 ($Q_O\uparrow$) & MiniMax-H3-Image & $49.7\%$ & $1.80$ & $6.906$ & $6.967$ & \first{7.006} & $+0.100$ \\
\midrule
ImgEdit-Bench (Macro / Micro$\uparrow$) & FLUX.1-dev & $21.7\%$ & $2.39$ & $3.556 / 3.548$ & $3.680 / 3.660$ & \first{3.769 / 3.780} & $+0.213 / +0.232$ \\
ImgEdit-Bench (Macro / Micro$\uparrow$) & Qwen-Image & $10.6\%$ & $2.63$ & $3.652 / 3.658$ & $3.793 / 3.809$ & \first{3.800 / 3.822} & $+0.148 / +0.164$ \\
ImgEdit-Bench (Macro / Micro$\uparrow$) & LongCat-Image & $15.7\%$ & $2.48$ & $3.759 / 3.783$ & $3.861 / 3.883$ & \first{3.942 / 4.015} & $+0.183 / +0.232$ \\
ImgEdit-Bench (Macro / Micro$\uparrow$) & MiniMax-H3-Image & $52.2\%$ & $1.72$ & $3.886 / 3.950$ & $3.921 / 3.977$ & \first{3.972 / 4.007} & $+0.086 / +0.057$ \\
\bottomrule
\end{tabular}%
}
\end{table}

\subsection{Coding Agent Backbone}
\label{app:vlm_agent}

Once the coding agent reliably writes short pixel-editing scripts, overall editing performance depends less on raw coding strength than on visual planning style and the frozen renderer (Table~\ref{tab:ablation_vlm_agent}). Holding the frozen MiniMax-H3-Image renderer and three-round loop fixed on GEditBench v2, swapping GPT-6.2 Sol (medium reasoning) for Claude Fable 5.2 (extra-high reasoning) changes overall Elo by only $2.8$ points ($1119.9$ vs.\ $1117.1$) and win rate by $0.4\%$ ($66.2\%$ vs.\ $65.8\%$), with both agents ranking first and second ahead of Nano-Banana-2 ($1099.4$) and GPT-Image-2 ($1092.1$). The two agents sit at different points along the consistency--adherence trade-off. Claude Fable 5.2 edits more aggressively and gains $+61.0$ Elo on instruction following ($1245.7$ vs.\ $1184.7$), whereas GPT-6.2 Sol preserves unedited regions more tightly ($+58.8$ Elo on visual consistency, $1202.7$ vs.\ $1143.9$). Visual quality stays nearly unchanged ($1042.9$ vs.\ $1038.8$), reflecting the shared frozen rendering~backbone.

\begin{table}[H]
\centering
\footnotesize
\renewcommand{\arraystretch}{0.92}
\setlength{\tabcolsep}{4.5pt}
\caption{\textbf{Coding agent ablation on GEditBench v2 (1,200 cases, 19-model strict-loss arena).} Holding the frozen MiniMax-H3-Image renderer and three-round loop fixed, swapping GPT-6.2 Sol (medium) for Claude Fable 5.2 (extra high) yields nearly identical overall Elo ($1119.9$ vs.\ $1117.1$) while trading visual consistency for instruction following. Reference models from the same 19-model arena are shown for scale.}
\label{tab:ablation_vlm_agent}
\resizebox{\linewidth}{!}{%
\begin{tabular}{@{}lccccccccc@{}}
\toprule
\multirow{2}{*}{\textbf{Model / Coding Agent}} & \multicolumn{2}{c}{\textbf{Visual Consistency}} & \multicolumn{2}{c}{\textbf{Instruction Following}} & \multicolumn{2}{c}{\textbf{Visual Quality}} & \multicolumn{3}{c}{\textbf{Overall}} \\
\cmidrule(lr){2-3} \cmidrule(lr){4-5} \cmidrule(lr){6-7} \cmidrule(lr){8-10}
 & \textbf{Elo}$\uparrow$ & \textbf{Win\%}$\uparrow$ & \textbf{Elo}$\uparrow$ & \textbf{Win\%}$\uparrow$ & \textbf{Elo}$\uparrow$ & \textbf{Win\%}$\uparrow$ & \textbf{Elo}$\uparrow$ & \textbf{Win\%}$\uparrow$ & \textbf{Rank}$\downarrow$ \\
\midrule
MiniMax-H3-Image (standalone) & 1109.1 & 60.5 & 1101.6 & 60.9 & 993.0 & 49.0 & 1050.5 & 56.8 & 7 \\
Nano-Banana-2 (closed-source) & 1142.6 & 64.6 & 1193.2 & 71.5 & 1029.5 & 54.4 & 1099.4 & 63.5 & 3 \\
GPT-Image-2 (closed-source) & 974.7 & 43.7 & \first{1254.6} & \first{77.8} & \first{1110.5} & \first{66.0} & 1092.1 & 62.5 & 4 \\
\midrule
\textbf{CaP (MiniMax-H3) w/ GPT-6.2 Sol (medium)} & \first{1202.7} & \first{71.7} & 1184.7 & 70.5 & \second{1042.9} & \second{56.4} & \first{1119.9} & \first{66.2} & \first{1} \\
\textbf{CaP (MiniMax-H3) w/ Claude Fable 5.2 (extra high)} & \second{1143.9} & \second{64.8} & \second{1245.7} & \second{77.0} & 1038.8 & 55.8 & \second{1117.1} & \second{65.8} & \second{2} \\
\bottomrule
\end{tabular}%
}
\end{table}

\end{document}